\documentclass[10pt]{article}
\usepackage[letterpaper,margin=0.97in,headheight=15pt,headsep=19pt,footskip=24pt]{geometry}
\usepackage{fontspec}
\usepackage{amsmath}
\usepackage{unicode-math}
\usepackage[round,authoryear]{natbib}
\setcitestyle{citesep={;},aysep={,},yysep={;}}
\usepackage{booktabs}
\usepackage{multirow}
\usepackage{graphicx}
\usepackage{microtype}
\usepackage[table]{xcolor}
\usepackage{enumitem}
\usepackage{xspace}
\usepackage{algorithm}
\usepackage{algpseudocode}
\usepackage{caption}
\usepackage{titlesec}
\usepackage{fancyhdr}
\usepackage{etoolbox}
\usepackage{adjustbox}
\usepackage[most]{tcolorbox}
\usepackage{hyperref}
\usepackage{url}

\definecolor{CarbonText}{HTML}{161616}
\definecolor{CarbonMuted}{HTML}{525252}
\definecolor{CarbonLine}{HTML}{C6C6C6}
\definecolor{CarbonBlue}{HTML}{0F62FE}
\definecolor{CarbonBlueDeep}{HTML}{0043CE}
\definecolor{CarbonLink}{HTML}{002D9C}
\definecolor{CarbonPale}{HTML}{F4F4F4}
\definecolor{CarbonBlue10}{HTML}{EDF5FF}
\definecolor{CarbonTableTint}{HTML}{F5F9FF}
\color{CarbonText}
\hypersetup{
  colorlinks=true,linkcolor=CarbonLink,citecolor=CarbonLink,
  urlcolor=CarbonLink,breaklinks=true,
  pdftitle={AnchorOpt: Structured Runtime Optimization in Agent Harnesses},
  pdfauthor={Wei Sun, Tenzin Gyaltsen, Ruofeng Liu, Linh Tran}
}

\allowdisplaybreaks[1]
\titleformat{\section}[hang]{\sffamily\bfseries\fontsize{12.3}{15}\selectfont\color{CarbonText}}{\textcolor{CarbonBlueDeep}{\thesection}}{0.7em}{}
\titlespacing*{\section}{0pt}{18pt plus 3pt minus 2pt}{10pt}
\titleformat{\subsection}[hang]{\sffamily\bfseries\fontsize{10.5}{13.5}\selectfont\color{CarbonText}}{\textcolor{CarbonBlueDeep}{\thesubsection}}{0.7em}{}
\titlespacing*{\subsection}{0pt}{15pt plus 2pt minus 2pt}{7pt}
\titleformat{\subsubsection}[hang]{\sffamily\bfseries\normalsize}{\thesubsubsection}{0.65em}{}
\titlespacing*{\subsubsection}{0pt}{12pt}{5pt}
\titleformat{\paragraph}[runin]{\sffamily\bfseries\normalsize}{\theparagraph}{0.55em}{}
\titlespacing*{\paragraph}{0pt}{10pt plus 2pt minus 2pt}{0.65em}

\DeclareCaptionFont{carboncaption}{\sffamily\small}
\arrayrulecolor{CarbonLine}

\algtext*{EndIf}
\algtext*{EndWhile}
\algrenewcommand\alglinenumber[1]{\sffamily\footnotesize\color{CarbonMuted}#1}
\algrenewcommand\algorithmiccomment[1]{\hfill{\sffamily\footnotesize\itshape\color{CarbonMuted}$\triangleright$~#1}}
\AtBeginEnvironment{algorithmic}{\setlength{\itemsep}{1.6pt}}

\renewcommand{\headrulewidth}{0.35pt}
\renewcommand{\footrulewidth}{0pt}
\fancypagestyle{plain}{\fancyhf{}\fancyfoot[R]{\sffamily\footnotesize\color{CarbonMuted}\thepage}\renewcommand{\headrulewidth}{0pt}}

\graphicspath{{./}{figures/}{../paper/iclr2027/}}

\newcommand{\anchoropt}{AnchorOpt\xspace}
\newcommand{\noop}{\textsc{NoOp}\xspace}
\newcommand{\reprompt}{\textsc{Reprompt}\xspace}
\newcommand{\suppress}{\textsc{Suppress}\xspace}
\newcommand{\substitute}{\textsc{Substitute}\xspace}
\newcommand{\transform}{\textsc{Transform}\xspace}

\title{AnchorOpt: Structured Runtime Optimization\\ in Agent Harnesses}

\author{%
    Wei Sun$^{1}$ \quad
    Tenzin Gyaltsen$^{2}$ \quad
    Ruofeng Liu$^{2}$ \quad
    Linh Tran$^{1}$\\[0.6em]
    \small $^{1}$IBM Research \qquad
    $^{2}$MIT
}
\date{}

\newcommand{\anchoroptrepo}{}

\makeatletter
\renewcommand{\maketitle}{%
  \begingroup
  \par\vspace{4pt}
  \noindent{\raggedright\sffamily\bfseries\fontsize{18.8}{22.8}\selectfont\@title\par}\vspace{12pt}
  \noindent{\raggedright\sffamily\fontsize{9.8}{13.2}\selectfont\@author\par}
  \ifdefempty{\anchoroptrepo}{}{%
    \vspace{5pt}\noindent{\sffamily\small
    \href{\anchoroptrepo}{Code: \texttt{\anchoroptrepo}}\par}}
  \vspace{8pt}
  \endgroup
}
\makeatother
\renewenvironment{abstract}{%
  \begin{tcolorbox}[
    enhanced,breakable,
    colback=CarbonBlue10,colframe=CarbonBlue10,
    boxrule=0pt,sharp corners,
    left=12pt,right=12pt,top=12pt,bottom=12pt,
    before skip=12pt,after skip=15pt]
  {\sffamily\bfseries\fontsize{10}{12}\selectfont Abstract\par}
  \vspace{4pt}
  \fontsize{9.5}{12.7}\selectfont\noindent\ignorespaces
}{\par\end{tcolorbox}}

\begin{document}
\maketitle
\thispagestyle{plain}

\begin{abstract}
Agent harnesses govern consequential runtime decisions around
language models, including tool invocation, persistent-state
modification, and error recovery. Optimizing these decisions
jointly is challenging: intervention placement determines what
can be observed and executed, signals and policies must be
designed together, and local modifications interact through
downstream trajectories.
We introduce
\anchoropt,
a structured runtime optimization framework that decomposes
this coupled runtime-control problem into tractable local
decisions within a fixed agent loop. First, backward
localization identifies
consequential decisions from residual failures, while
runtime boundaries constrain observable signals and feasible
interventions. Second, the optimizer searches for local
policies under available signals and expands the signal
representation when search stalls. Third, accepted controllers
are installed sequentially, with residuals re-mined and
candidates evaluated against the evolving incumbent by
their downstream task value. The resulting controllers have
explicit runtime activation and execution semantics.
Experiments on BFCL Agent Memory and AppWorld demonstrate improvements across multiple host models and environments. We further show that local runtime optimization can complement global prompt optimization, yielding additional gains when composed with GEPA. Finally, we evaluate optimization and deployment costs, cross-host transfer, repeated-execution reliability, and constraint-mitigation trade-offs.
\end{abstract}

\section{Introduction}
\label{sec:introduction}

LLM agents repeatedly make consequential runtime decisions:
whether to invoke tools, modify persistent state, retrieve
information, recover from errors, or terminate. These
decisions are interdependent: an inappropriate memory write
may cause a retrieval failure several steps later, while
a locally sensible recovery action may degrade subsequent
performance. Improving agent performance and reliability
therefore requires optimizing not only the language model,
but also the execution system governing its interactions
with tools, state, and the environment.

Recent approaches have demonstrated the value of optimizing
prompts and compound LM programs
\citep{khattab2024dspy,agrawal2025gepa},
workflows \citep{zhang2025aflow},
and increasingly the agent harness itself
\citep{lee2026metaharness,zhang2026selfharness,lin2026ahe}.
Yet harness optimization presents a challenging sequential
decision problem. Agent execution may involve stochastic
generation, large action spaces, and long horizons, with
earlier actions changing the states and decisions encountered
later. Failures may become observable only long after the
decisions responsible for them. Moreover, the information
available and corrective actions feasible at any point
depend on when intervention occurs: a proposed tool call
can be modified before execution, whereas its realized
result is observable only afterward. Optimizing a harness
thus requires jointly determining \emph{where} to intervene,
\emph{what} to observe, \emph{how} to act, and which
interventions to deploy together. The resulting search
over interacting runtime policies and their possible
continuations can become computationally prohibitive.

\begin{figure}[t]
    \centering
    \includegraphics[width=\linewidth]{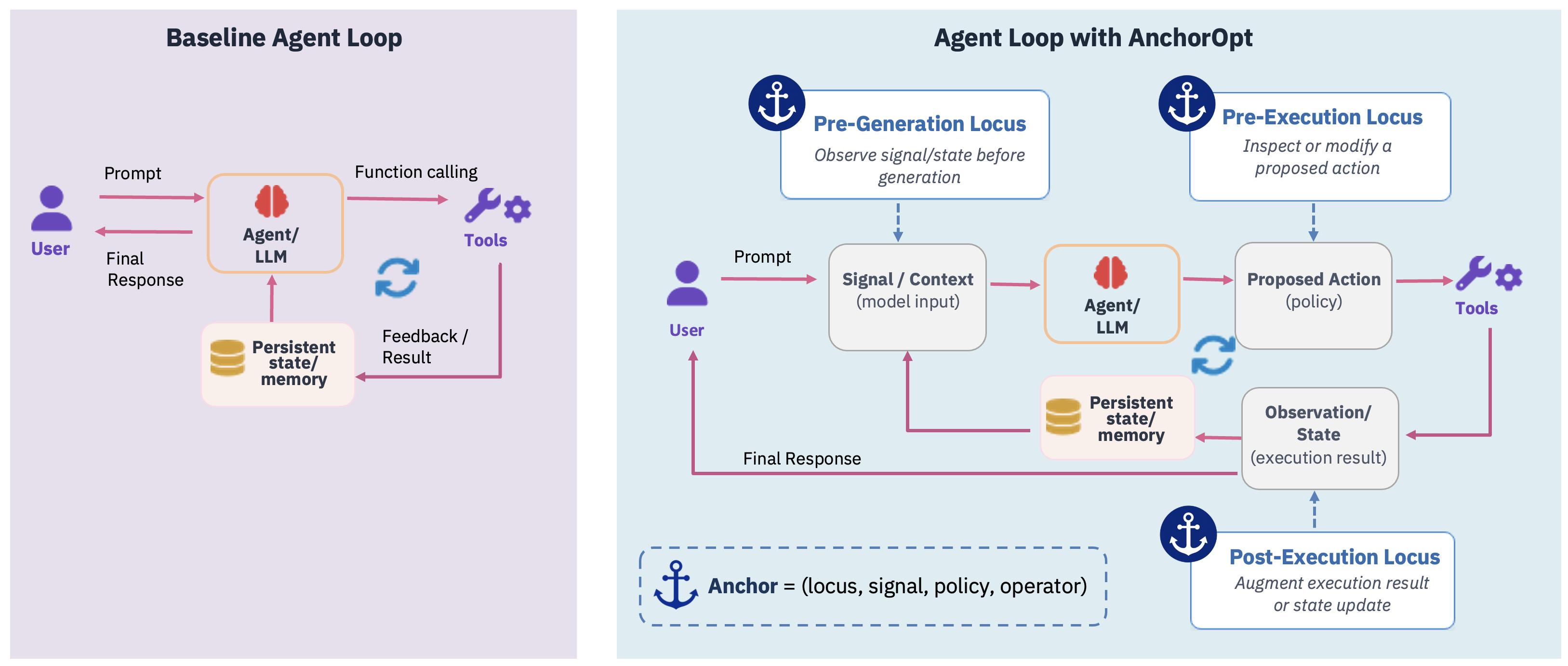}
    \caption{
   Baseline agent execution (left) and \anchoropt runtime
control (right). Each runtime boundary constrains the
observable signals and feasible interventions of its
local controller. The operator choice shown separately in the figure
is part of the executable policy $\mu$ in Eq.~\eqref{eq:anchor}.
    }
    \label{fig:loop}
\end{figure}

We introduce \anchoropt, a framework that makes
harness optimization more tractable by representing
runtime control as constrained local decision problems.
As illustrated in Figure~\ref{fig:loop}, each decision
boundary restricts both observable information and
feasible interventions, eliminating invalid
signal--action combinations before evaluation.
The resulting controllers implement executable
conditional control flow rather than merely modifying
the host model's instructions: the runtime evaluates
locally observable conditions, dispatches the
prescribed intervention when applicable, and
otherwise preserves native execution.

We focus on runtime harness optimization rather than
open-ended harness architecture design. \anchoropt
retains the underlying agent loop and its components,
and optimizes conditional interventions at exposed
runtime decision boundaries.
Within this constrained space, \anchoropt improves
tractability in two additional ways. First, it alternates
between searching for local intervention policies under
a fixed signal representation and expanding that
representation only when no further improvement can
be found. Second, it constructs the controller portfolio
sequentially rather than optimizing all interacting
controllers jointly. Each accepted controller updates
the incumbent harness, after which residual failures
are re-mined to guide subsequent search. Together,
these design choices replace a large, coupled
harness-design problem with a sequence of smaller,
empirically evaluated optimization problems, while
retaining end-to-end task performance as the criterion
for accepting interventions.

A central component is backward localization:
the point where a failure becomes visible need not
be the most effective place to intervene.
\anchoropt traces residual failures to earlier
consequential decisions and searches for locally
observable conditions under which feasible interventions
improve downstream outcomes. In this way, the framework
provides structured, decision-local control without
requiring an explicit model of the agent's transition
dynamics or exhaustive search over possible harnesses.
Our contributions are:

\begin{itemize}[
    leftmargin=1.5em,
    itemsep=2pt,
    topsep=3pt
]

\item \textbf{A structured formulation of runtime
harness optimization.}
We represent harness adaptation as optimization over
boundary-conditioned local decision spaces, in which
observability and feasible actions are jointly constrained
by runtime location. This formulation prunes infeasible
interventions and decomposes a coupled runtime-control
problem into a collection of mechanically valid local
search spaces.

\item \textbf{A decomposed optimization algorithm.}
We combine backward failure localization,
alternating signal--policy search, and sequential
portfolio construction against a moving incumbent.
This avoids unrestricted joint search over signal
representations, local policies, and interacting
controllers, while retaining empirical downstream
value as the criterion for accepting improvements.

\item \textbf{An empirical investigation of
effectiveness, structure, and portability.}
Across tool-use and memory-intensive agent
benchmarks, we study controller effectiveness,
intervention placement, and optimization and
deployment costs. We further examine frozen
composition with global prompt optimization,
zero-shot transfer across compatible BFCL hosts,
reliability, and constraint mitigation.

\end{itemize}

\section{Related Work}
\label{sec:related_work}

\paragraph{Optimization around fixed language models.}
TextGrad~\citep{yuksekgonul2024textgrad},
DSPy~\citep{khattab2024dspy}, and
GEPA~\citep{agrawal2025gepa} optimize instructions
or compound LM programs, while
ACE~\citep{zhang2025ace} adapts evolving contexts.
Automated agent design further searches over workflows
and agent architectures, including
AFlow~\citep{zhang2025aflow} and
ADAS~\citep{hu2025automated}, alongside related
approaches \citep{ye2026mce,shang2025agentsquare,
yuan2025evoagent}.
Recent work extends optimization to the execution
harness itself. Self-Harness~\citep{zhang2026selfharness}
mines failures, proposes harness modifications, and
regression-tests changes. Other approaches search
executable harness programs or guide harness evolution
through failure attribution, persistent refinement,
retrospective trajectories, and structured patching
\citep{lee2026metaharness,lin2026ahe,
karten2026prime,pan2026evolving,park2026autosaddler}.
\anchoropt complements these approaches by structuring
the runtime-control search space around
boundary-conditioned observation and action sets,
alternating signal--policy search, and sequential
controller selection.

\paragraph{Runtime control and failure localization.}
Reflexion~\citep{shinn2023reflexion} uses failure
feedback to guide subsequent attempts. Related work
introduces runtime enforcement and conditional
guardrails
\citep{wang2025agentspec,chen2025agentguard},
while execution-level evaluation and trace analysis
investigate agent risks, failure taxonomies,
intermediate-step assessment, and error localization
\citep{ruan2024toolemu,cemri2025mast,
deshpande2025trail,zhuge2024agentjudge}.
\anchoropt distinguishes failure diagnosis from
intervention optimization: the observed failure
need not identify the most effective decision boundary
for correction, and a mechanically valid repair
need not improve downstream task performance.

\paragraph{Sequential optimization and credit assignment.}
Backward localization relates to hindsight and
counterfactual credit assignment
\citep{foerster2018coma,harutyunyan2019hca,
mesnard2021cca} and trajectory-level agent learning
\citep{luo2025agent}.
Recent work also advocates Bayesian decision-making
at the agent orchestration layer
\citep{papamarkou2026position}.
Building on a decision-centric perspective
\citep{tsiourvas2025causal,sun2026decisioncentric},
\anchoropt optimizes feasible runtime controllers
around a fixed model through empirical downstream
evaluation, without requiring an explicit
environment model.

\section{Structured Runtime Optimization}
\label{sec:framework}

\subsection{From Global Harness Optimization to Local Decisions}
\label{sec:formulation}

Given a native harness with a fixed host model, optimization
tasks and evaluation criteria, a runtime adapter, an optimization
model, and a search budget, \anchoropt returns an ordered
portfolio of learned runtime rules, which we refer to as \emph{anchors}. The adapter
exposes where the agent can be observed and intervened upon,
and what actions are executable there; the learned anchors
specify when and how to intervene.

Let $H_0$ denote the native harness. A portfolio
$\mathcal P=(A_1,\ldots,A_K)$ is an ordered collection
of anchors installed into it; $H_0\oplus\mathcal P$
denotes the resulting execution system. The objective
is to improve downstream task reward subject to
applicable safety and resource constraints. Our experiments
primarily use task success; latency, execution cost, and
intervention frequency can also enter the objective.

\paragraph{Boundaries define feasible local decision problems.}
At each exposed runtime boundary, an anchor can use
only information available at that point and actions
executable in the current state. Thus, selecting a
boundary jointly restricts what an anchor can observe
and what it can still change. Table~\ref{tab:boundaries}
illustrates three generic boundaries; their formal
observation and action spaces are defined in
Appendix~\ref{app:formal_objective}.

\begin{table}[t]
\centering
\small
\setlength{\tabcolsep}{4pt}
\begin{tabular}{
p{0.19\linewidth}
p{0.37\linewidth}
p{0.36\linewidth}}
\toprule
Boundary & Available information
& Possible control semantics \\
\midrule

Pre-generation
& Current context and persistent state;
  no proposed call yet
& Change/augment context or request a new
  generation; cannot inspect a future proposed call \\

Post-generation / pre-execution
& Proposed response or tool call and its
  arguments, plus current state
& Pass through, request reconsideration,
  suppress or replace a pending call when executable \\

Post-execution
& Realized tool result/error and updated state
& Route recovery or transform the observation/state
  for future decisions; cannot undo completed
  execution merely by suppressing it \\

\bottomrule
\end{tabular}
\caption{
Runtime boundaries constrain observable information
and feasible interventions.
}
\label{tab:boundaries}
\end{table}

\paragraph{Boundary-conditioned anchors.}
An anchor is a local controller
\begin{equation}
A=(\ell,\phi,\mu),\qquad
z=\phi(o),\quad u=\mu(z),
\label{eq:anchor}
\end{equation}
where $\ell$ specifies the runtime boundary,
$\phi$ extracts a decision-relevant representation
$z$ from the local observation, and $\mu$ maps that
representation to a runtime action executable at that boundary.
The representation may include both triggering
conditions and typed information needed to
parameterize the intervention.

Typical operator types preserve native execution
(\noop), reprompt the model (\reprompt),
suppress a pending call (\suppress),
substitute a pending call (\substitute),
or transform intermediate information (\transform).
These denote executed behavior rather than
instructions or telemetry labels. Their feasibility
depends on the boundary and realized local state;
we assume \noop is always feasible.

\paragraph{The constrained controller space.}
At each boundary, the available signal extractors and
executable actions delimit which anchors can be proposed.
This boundary-conditioned representation eliminates invalid
observation--action combinations before empirical evaluation.
The formal feasible controller space is defined in
Appendix~\ref{app:formal_objective}.

\paragraph{The remaining optimization challenge.}
Feasibility pruning alone does not solve
the runtime-control optimization problem. Even within
the constrained space, signal representations and intervention
policies are coupled, controllers interact through
downstream execution, and their effects must be
evaluated over stochastic trajectories. Jointly
optimizing these choices and the resulting portfolio
remains computationally challenging.
\anchoropt therefore combines boundary-conditioned
search with alternating signal--policy optimization
and sequential portfolio improvement, as developed
next.

\subsection{Decomposing Harness Search}
\label{sec:decomposition}

Runtime harness optimization couples intervention placement,
signal representation, local policy design,
and controller interactions.
\anchoropt makes this search more tractable through
three complementary decompositions.

\paragraph{1. Boundary-conditioned search and backward localization.}
\anchoropt restricts search to a small operator
vocabulary at three types of runtime boundary:
pre-generation, post-generation/pre-execution,
and post-execution. Each boundary jointly constrains
observable information and executable actions,
eliminating infeasible signal--action combinations
before evaluation. Backward localization further
focuses search on consequential decisions implicated
by residual failures, rather than every possible
intervention point. Together, these restrictions
replace open-ended harness modifications with
smaller, mechanically feasible local decision
problems. Each candidate specifies executable
conditional control, allowing its activation,
downstream value, and interactions with the
incumbent portfolio to be evaluated explicitly.

\paragraph{2. Alternating signal and policy search.}
Even at a fixed boundary, controller design couples
the representation $\phi$ with the response policy
$\mu$. Searching over all representations and
policies jointly can require evaluating many
combinations.

\anchoropt instead searches feasible policies
using the currently available signals.
If completed, budgeted search yields no
accepted controller while consequential residuals
remain, it holds the portfolio fixed and expands
the set of checkable signals. This separates policy
improvement from representational expansion, rather than repeatedly
restarting an unrestricted joint search.

Changing the boundary and expanding signals are
distinct: the former changes the feasible local
decision problem, whereas the latter changes what
can be represented within it. We use
``block-coordinate-style'' to describe this
discrete alternating search, not continuous
coordinate descent.

\paragraph{3. Sequential portfolio optimization and
counterfactual evaluation.}
Local controllers interact through trajectories and persistent state, so
their effects depend on the installed portfolio. \anchoropt builds the
portfolio one controller at a time. Backward localization identifies
intervention points implicated in residual failures. Forward evaluation
estimates the marginal value of adding candidate $A$ to the incumbent
$\mathcal P_k$ as
\begin{equation}
\widehat\Delta_d(A\mid\mathcal P_k)=
\widehat J_d(\mathcal P_k\oplus A)
-\widehat J_d(\mathcal P_k),
\qquad d\in\{\mathrm{train},\mathrm{dev}\},
\label{eq:marginal}
\end{equation}
where $\widehat J_d$ estimates $J$ on split $d$. In our experiments, for models which exhibit high run-to-run variability, we average five evaluations per candidate to obtain more stable estimates of candidate performance. 
Promotion of a candidate requires passing the validity checks
(Appendix~\ref{app:acceptance}) and satisfying
\[
\widehat\Delta_{\mathrm{train}}(A\mid\mathcal P_k)>0,
\qquad
\widehat\Delta_{\mathrm{dev}}(A\mid\mathcal P_k)\geq 0.
\]
After accepting $A$, \anchoropt sets $\mathcal P_{k+1}=\mathcal P_k\oplus A$,
regenerates trajectories under the updated portfolio, and re-mines residual
failures.
This makes runtime harness optimization more tractable by limiting each round to evaluating single-controller additions to the current portfolio.

\paragraph{Optimization procedure.}
Starting from the native harness, \anchoropt executes the agent,
examines residual failures, localizes consequential boundaries,
and proposes candidate anchors. It evaluates each candidate
against the current portfolio and, upon acceptance, regenerates
trajectories and re-mines residual failures. When no candidate
is accepted, it can expand the checkable signals within the
remaining budget. Full pseudocode is in
Appendix~\ref{app:full_algorithm} (Algorithm~\ref{alg:anchoropt}).

\subsection{Autonomous Learning Architecture and Deployment}
\label{sec:architecture}

\anchoropt separates a reusable optimization core
from an environment-specific runtime adapter.
The core orchestrates failure attribution,
signal--policy search, counterfactual evaluation,
and sequential portfolio construction. The adapter
exposes the host agent's runtime boundaries,
observable information, feasible actions, and
executable intervention semantics. This separation
allows the same optimization procedure to operate
within different agent environments while
constraining proposals to feasible local controllers.
The adapter defines available capabilities, whereas
\anchoropt learns their conditional use; implementation
and integration details appear in Appendix~\ref{app:adapter}.

\paragraph{Structured failure attribution and proposal.}
An optimization model supports autonomous learning
in two roles. As a failure attributor, it analyzes
residual trajectories and identifies consequential
runtime decisions, including earlier decisions
implicated in downstream failures. As a controller
proposer, it constructs candidate anchors
$A=(\ell,\phi,\mu)$ subject to the feasibility
constraints at the localized runtime boundaries.
The same model may perform both roles.

Unlike open-ended harness-edit proposals, each
candidate must specify where control is exercised,
which locally observable conditions determine
its activation, and what executable intervention
follows. The optimization model proposes these
conditional controllers, but the runtime evaluates
their conditions and enforces their control flow.
Their downstream value is established through
empirical evaluation, not the optimization model's
assessment.

\paragraph{Host model and deployment.}
The host model is the fixed language model whose
agent behavior is being optimized; it may be
identical to or different from the optimization
model. After learning, the deployed system consists
of the host model, runtime adapter, and accepted
controller portfolio. The optimization core and
optimization model are not required during ordinary
inference unless explicitly invoked by a deployed
controller.

\section{Experiments}
\label{sec:experiments}

We first evaluate end-to-end task performance on BFCL Agent Memory
\citep{patil2025bfcl} and AppWorld \citep{trivedi2024appworld},
using BFCL as a running example to examine learned controllers
and their relationship to global prompt and harness optimization.
We also test zero-shot transfer of learned BFCL controllers
across host models. We then investigate repeated-execution
reliability on $\tau$-bench \citep{yao2024taubench},
constraint compliance and intervention cost on CCTU
\citep{ye2026cctu}, and autonomous versus human-guided
controller discovery.

\paragraph{Experimental setup.}
We compare the native harness $H_0$, GEPA
\citep{agrawal2025gepa} (global prompt optimization),
Self-Harness \citep{zhang2026selfharness}
(open-ended harness edits), and \anchoropt
(structured local controllers).

We study MiniMax M2.5 \citep{chen2026minimax},
Qwen3.6-35B-A3B \citep{qwen3.6-35b-a3b},
Gemma 4 12B \citep{gemmateam2026gemma4}, and Granite
4.1-8B and 4.1-30B \citep{granite2026} and
4.2-8B and 4.2-30B \citep{granite42_2026}.
The host model executes the agent, while the optimization
model diagnoses failures and proposes modifications.
Unless otherwise specified, the same model serves both roles;
``Opus $\to$ Granite 4.1-8B'' denotes Claude Opus 5
\citep{anthropic2026opus5} as the optimization model
and Granite as the host.

\subsection{End-to-End Task Performance on BFCL and AppWorld}
\label{sec:bfcl}

Tables~\ref{tab:bfcl_primary} and~\ref{tab:appworld_primary}
compare \anchoropt with the native harness $H_0$, GEPA, and
Self-Harness on BFCL Agent Memory and AppWorld.
We report task success and percentage-point changes relative
to each method's own native reference, emphasizing frozen
test evaluation. ``$H_0$ retained'' means that no candidate
modification was deployed, while ``$H_0$ returned'' means that
GEPA selected its original prompt unchanged.  Experimental configurations
and per-arm provenance are detailed in
Appendix~\ref{app:experiments}.

\begin{table}[t]
\centering
\small
\setlength{\tabcolsep}{3pt}
\renewcommand{\arraystretch}{1.2}
\begin{adjustbox}{max width=\linewidth}
\begin{tabular}{@{}l l l l l >{\columncolor{CarbonTableTint}[\tabcolsep][0pt]}l@{}}
\toprule
\textbf{Model} & \textbf{Split} & $H_0$ & \textbf{GEPA} & \textbf{Self-Harness} & \textbf{\anchoropt} \\
\midrule
MiniMax M2.5
 & TRAIN+DEV
 & $23.7\%$
 & $34.0\%$ $(+10.3\,\mathrm{pp})$
 & $H_0$ retained
 & $26.0\%$ $(+2.2\,\mathrm{pp})$ \\
 & TEST
 & $42.7\%$
 & $58.7\%$ $(+16.0\,\mathrm{pp})$
 & $H_0$ retained
 & $46.7\%$ $(+4.0\,\mathrm{pp})$ \\
\addlinespace[3pt]
Qwen3.6-35B
 & TRAIN+DEV
 & $39.8\%$
 & $39.3\%$ $(-0.5\,\mathrm{pp})$
 & $H_0$ retained
 & $H_0$ retained \\
 & TEST
 & $19.1\%$
 & $35.7\%$ $(+16.7\,\mathrm{pp})$
 & $H_0$ retained
 & $H_0$ retained \\
\addlinespace[3pt]
Gemma 4 12B
 & TRAIN+DEV
 & $25.4\%$
 & $36.0\%$ $(+10.6\,\mathrm{pp})$
 & $H_0$ retained
 & $45.7\%$ $(+20.3\,\mathrm{pp})$ \\
 & TEST
 & $19.0\%$
 & $29.8\%$ $(+10.8\,\mathrm{pp})$
 & $H_0$ retained
 & $30.0\%$ $(+11.0\,\mathrm{pp})$ \\
\addlinespace[3pt]
Opus $\to$ Granite 4.1-8B
 & TRAIN+DEV
 & $30.0\%$ 
& $31.0\%$ $(+1.0\,\mathrm{pp})$
 & $31.9\%$ $(+1.9\,\mathrm{pp})$
 & $37.6\%$ $(+7.6\,\mathrm{pp})$ \\
 & TEST
 & $16.7\%$
 & $19.1\%$ $(+2.4\,\mathrm{pp})$
 & $19.8\%$ $(+3.1\,\mathrm{pp})$
 & $21.4\%$ $(+4.8\,\mathrm{pp})$ \\
\addlinespace[3pt]
Granite 4.2-8B
 & TRAIN+DEV
 & $38.9\%$
 & $H_0$ returned
 & $H_0$ retained
 & $49.8\%$ $(+10.9\,\mathrm{pp})$ \\
 & TEST
 & $19.0\%$
 & $H_0$ returned
 & $H_0$ retained
 & $28.6\%$ $(+9.5\,\mathrm{pp})$ \\
\addlinespace[3pt]
Granite 4.2-30B
 & TRAIN+DEV
 & $35.6\%$
 & $47.9\%$ $(+12.2\,\mathrm{pp})$
 & $48.2\%$ $(+12.5\,\mathrm{pp})$
 & $48.8\%$ $(+13.2\,\mathrm{pp})$ \\
 & TEST
 & $25.0\%$
 & $35.7\%$ $(+10.7\,\mathrm{pp})$
 & $38.1\%$ $(+13.1\,\mathrm{pp})$
 & $34.5\%$ $(+9.5\,\mathrm{pp})$ \\
\bottomrule
\end{tabular}
\end{adjustbox}
\caption{BFCL v4 Agent Memory strict task success (\%). We report means over five matched runs for Gemma TEST $H_0$ and
\anchoropt (Table~\ref{tab:gemma_test_repetitions}) and single-run
scores for all other configurations.
Full provenance is in Appendix~\ref{app:bfcl_table_provenance}.}
\label{tab:bfcl_primary}
\end{table}

\begin{table}[t]
\centering
\small
\setlength{\tabcolsep}{3pt}
\renewcommand{\arraystretch}{1.2}
\begin{adjustbox}{max width=\linewidth}
\begin{tabular}{@{}l l l l l >{\columncolor{CarbonTableTint}[\tabcolsep][0pt]}l@{}}
\toprule
\textbf{Model} & \textbf{Split} & $H_0$ & \textbf{GEPA} & \textbf{Self-Harness} & \textbf{\anchoropt} \\
\midrule
MiniMax M2.5
 & TRAIN+DEV
 & $65.6\%$
 & $71.1\%$ $(+5.5\,\mathrm{pp})$
 & $68.9\%$ $(+3.3\,\mathrm{pp})$
 & $70.6\%$ $(+5.0\,\mathrm{pp})$ \\
 & TEST
 & $54.4\%$ / $55.2\%$
 & $62.8\%$ $(+8.3\,\mathrm{pp})$
 & $61.7\%$ $(+7.2\,\mathrm{pp})$
 & $60.6\%$ $(+5.4\,\mathrm{pp})$ \\
\addlinespace[3pt]
Qwen3.6-35B
 & TRAIN+DEV
 & $75.6\%$
 & $71.7\%$ $(-3.9\,\mathrm{pp})$
 & $H_0$ retained
 & $H_0$ retained \\
 & TEST
 & $58.9\%$
 & $51.1\%$ $(-7.8\,\mathrm{pp})$
 & $H_0$ retained
 & $H_0$ retained \\
\addlinespace[3pt]
Granite 4.1-30B
 & TRAIN+DEV
 & $30.0\%$
 & $H_0$ returned
 & $H_0$ retained
 & $33.3\%$ $(+3.3\,\mathrm{pp})$ \\
 & TEST
 & $26.7\%$
 & $H_0$ returned
 & $H_0$ retained
 & $30.0\%$ $(+3.3\,\mathrm{pp})$ \\
\bottomrule
\end{tabular}
\end{adjustbox}
\caption{AppWorld task-goal completion (TGC, \%).
Further details appear in
Appendix~\ref{app:appworld_details}.}
\label{tab:appworld_primary}
\end{table}

\paragraph{Optimization cost and deployment overhead.}
We compare \anchoropt, GEPA, and Self-Harness by total student and optimizer
tokens. Full-run costs partly reflect repeated candidate evaluations on Gemma
and MiniMax, whose generations are more variable than Granite's greedy outputs.
At matched optimization-token budgets, \anchoropt achieves higher TRAIN+DEV
success in five of six comparisons. Self-Harness scores higher in its
Granite 4.2-30B comparison. 
TEST scores evaluate the final frozen harnesses at their full-run costs.

We also measure the inference cost of deploying learned
controllers. Evaluating their activation conditions
introduces negligible overhead (approximately $4\,\mu$s
per decision), while additional model calls primarily
arise when interventions trigger retrieval or verification.
Across the three BFCL hosts studied, end-to-end input-token
consumption increases by 18--43\% relative to the native
harness, accounting for both processing prior conversations
into memory and answering subsequent queries.
These results characterize the trade-off between improved
task success and additional inference expenditure.
Detailed comparisons and cost accounting appear in
Appendix~\ref{app:cost_comparison}.

\paragraph{Comparison with Self-Harness:
Why structured runtime optimization matters.}
Self-Harness is our closest conceptual comparison: both methods
optimize the execution harness around a fixed language model.
However, Self-Harness searches open-ended source-level
modifications, whereas \anchoropt restricts search to
boundary-conditioned controllers with explicitly observable
signals and feasible actions.

The results illustrate the value of this structured search
space. Across six BFCL hosts, Self-Harness produces successful
harness modifications on only two, retaining the native harness
on the other four. On BFCL with MiniMax, Self-Harness retains
the native harness, while \anchoropt improves strict test success
by $4.0$ percentage points. On AppWorld with Granite 4.1-30B,
Self-Harness again retains $H_0$, while a learned \anchoropt
controller improves test TGC by $3.3$ points.

By restricting proposals to consequential runtime boundaries
and executable local actions, \anchoropt avoids searching
over arbitrary source edits and can evaluate controller
activation and downstream value against the current
incumbent. The AppWorld controllers illustrate this
mechanism: both act after generation but before tool
execution, addressing proposed actions that could
otherwise produce incomplete data or target nonexistent
APIs. The detailed intervention comparisons appear in
Appendix~\ref{app:appworld_details}.

\paragraph{Comparison with GEPA: Why local control matters.}
GEPA provides a different and complementary optimization
surface: it learns a shared prompt that can substantially
improve overall agent behavior. On Gemma 4 12B, the five-block
\anchoropt TEST mean ($30.0\%$) is close to GEPA's
single-run score ($29.8\%$). On BFCL with Qwen, GEPA
raises test success from $19.1\%$ to $35.7\%$.
However, this aggregate improvement conceals heterogeneous
effects across memory backends. Recursive-summary improves
from $7/20$ to $17/20$ and vector memory from $6/40$
to $11/40$, while key--value memory falls from $3/24$
to $2/24$. On Qwen's TRAIN split, opposing backend
changes of $-13$, $+10$, and $+2$ cases nearly cancel
in the aggregate.

These results motivate finer-grained control rather than
showing that global prompt optimization is ineffective.
GEPA's learned prompt can itself contain backend-specific
instructions, but the shared prompt is applied across
queries and its execution is mediated by the host model.
In contrast, an \anchoropt controller specifies a runtime
boundary and an explicit activation condition, allowing
an intervention to be dispatched only in the local states
for which it was designed. Other states follow native
execution unless affected indirectly through subsequent
trajectory or state changes. Thus, local control offers
a way to target heterogeneous residual failures without
requiring the same intervention to be applied throughout
the agent's execution.

\paragraph{When do global and local optimization complement each other?}
GEPA optimizes a globally applied prompt, whereas
\anchoropt learns conditional runtime controllers.
We first combine independently optimized, frozen GEPA
prompts and \anchoropt portfolios, without further
learning or selection (Table~\ref{tab:gepa_complementarity}).
On Granite 4.2-30B, composition reaches $36/84$ test
successes, versus $30/84$ for GEPA and $29/84$ for
\anchoropt alone. On Gemma 4 12B, the corresponding
single-execution scores are $38/84$, $25/84$, and $27/84$.

\begin{table}[t]
\centering
\small
\setlength{\tabcolsep}{4pt}
\renewcommand{\arraystretch}{1.10}
\begin{tabular}{@{}llrrrr@{}}
\toprule
Host & Split & $H_0$ & GEPA & \anchoropt & Combined \\
\midrule
Granite 4.2-30B & TRAIN+DEV (303) & 108 & 145 & 148 & \textbf{150} \\
 & TEST (84) & 21 & 30 & 29 & \textbf{36} \\
\addlinespace[2pt]
Gemma 4 12B & TRAIN+DEV (303) & 77 & 109 & 137 & 133 \\
 & TEST (84) & 11 & 25 & 27 & \textbf{38} \\
\bottomrule
\end{tabular}
\caption{Complementarity study of GEPA and \anchoropt on BFCL. The combined configuration pairs the
GEPA-optimized prompt with the frozen \anchoropt controller portfolio. }
\label{tab:gepa_complementarity}
\end{table}

Combining \anchoropt with GEPA does not always produce additive gains. On TRAIN+DEV, the combination improves over GEPA by only five cases on Granite, while on Gemma it performs four cases worse than \anchoropt alone. This suggests substantial overlap in the improvements made by the two methods. On test, the combination is more promising: adding \anchoropt to GEPA yields six additional successes on Granite (paired-bootstrap $95\%$ interval $[-2,+14]$) and 13 on Gemma ($[+7,+20]$). However, Granite's gain is not statistically significant, and Gemma's result is based on a single stochastic execution.

The overlap can be explained partly by changes in runtime behavior. On Granite's TRAIN+DEV queries, GEPA reduces the number of episodes activating pre-execution controllers from $35$ to $0$ (key--value), $43$ to $4$ (vector), and $61$ to $15$ (recursive-summary), suggesting that GEPA already addresses some of the same failures. MiniMax experiments show a similar pattern: a vector retrieval controller adds no benefit to GEPA, while interventions targeting memory capacity and write-side failures provide additional gains.

These findings suggest that \anchoropt and GEPA are complementary when they address different remaining failures, but their improvements can overlap. This motivates \anchoropt's approach of identifying residual failures and optimizing against the current harness. The composition experiments use frozen controllers without re-optimization against GEPA (Appendix~\ref{app:minimax_composition}).

\paragraph{Zero-shot cross-host portability.}
To evaluate whether learned controllers generalize across models, we install
Granite 4.2-30B's frozen 11-controller BFCL portfolio unchanged on four other
hosts, without relearning or target-specific selection
(Table~\ref{tab:portability}). For Gemma and MiniMax, we average five matched
TEST blocks to reduce the effect of run-to-run variability. For Granite
4.2-8B and Qwen, native reruns reproduced the archived per-query outcomes,
and the two transfer runs agreed on every query, so we report one TEST result
per configuration. Across the same five Gemma TEST blocks, the transferred
portfolio gains $19.0$ percentage points and the Gemma-trained portfolio gains
$11.0$ (Table~\ref{tab:bfcl_primary}). Granite 4.2-8B also benefits, with a smaller
TEST gain. Results on MiniMax are mixed, and Qwen shows no net TEST
improvement.

These results demonstrate that controllers learned on one host can improve another without additional optimization, but transfer is not universally beneficial. Its effectiveness depends on whether the target host encounters similar failures and runtime conditions. Thus, portability concerns the reuse of learned interventions across compatible hosts, rather than guaranteed performance gains across models. Experimental details can be found in Appendix~\ref{app:portability}.

\begin{table}[t]
\centering
\small
\setlength{\tabcolsep}{4pt}
\renewcommand{\arraystretch}{1.08}
\begin{tabular}{@{}lrrrr@{}}
\toprule
& \multicolumn{2}{c}{TRAIN+DEV (303)}
& \multicolumn{2}{c}{TEST (84)} \\
\cmidrule(lr){2-3}\cmidrule(l){4-5}
Target host & $H_0$ (\%) & $\Delta$ (pp)
& $H_0$ (\%) & $\Delta$ (pp) \\
\midrule
Granite 4.2-8B & 38.9 & $+12.5$ & 19.0 & $+4.8$ \\
Gemma 4 12B & 27.1 & $+16.7$ & 19.0 & $+19.0$ \\
MiniMax M2.5 & 41.5 & $+4.4$ & 29.3 & $+3.3$ \\
Qwen3.6-35B & 28.4 & $+2.6$ & 32.1 & $+0.0$ \\
\bottomrule
\end{tabular}
\caption{Zero-shot transfer of Granite 4.2-30B's frozen BFCL
portfolio. See Appendix~\ref{app:portability}.}
\label{tab:portability}
\end{table}

\subsection{Repeated-Execution Reliability on \texorpdfstring{$\tau$}{tau}-bench}
\label{sec:reliability}

End-to-end task success does not reveal whether an agent
succeeds consistently across repeated executions.
On $\tau$-bench~\citep{yao2024taubench}, we measure
$\mathrm{pass}^k$, the fraction of tasks successful in
all $k$ repeated trials.

Table~\ref{tab:tau_reliability} illustrates the
reliability benefit of learned runtime control.
On Granite 4.1-30B airline tasks, \anchoropt raises
single-run success by $16.2$ percentage points and
four-run reliability by $35.0$ points. Seven of twenty
tasks succeed in all four trials under \anchoropt,
compared with none under the native harness.
Across nine matched host--domain cells, \anchoropt
improves mean single-run success by $3.6$ percentage
points. 
Full per-cell results and comparisons with GEPA
and Self-Harness appear in
Appendix~\ref{app:tau2_frameworks}.
\begin{table}[t]
\centering
\small
\setlength{\tabcolsep}{10pt}
\renewcommand{\arraystretch}{1.15}
\begin{tabular}{@{}lccc@{}}
\toprule
Metric & $H_0$ & \anchoropt & Gain (pp) \\
\midrule
$\mathrm{pass}^1$ & 0.188 & \textbf{0.350} & +16.2 \\
$\mathrm{pass}^4$ & 0.000 & \textbf{0.350} & +35.0 \\
\bottomrule
\end{tabular}
\caption{Repeated-execution reliability on $\tau$-bench
with Granite 4.1-30B on airline tasks ($n=20$).
$\mathrm{pass}^k$ measures success in all $k$
executions of the same task.}
\label{tab:tau_reliability}
\end{table}

\subsection{Constraint Mitigation and Intervention Cost on CCTU}
\label{sec:cctu}

Task success alone does not capture whether an agent
respects constraints along the way. In consequential
workflows, an invalid action may incur costs or
irreversible effects even if the agent eventually
completes the task. CCTU~\citep{ye2026cctu}
provides a setting to examine whether runtime control
can mitigate violations before a proposed response
is committed.

We conduct a focused ablation with one
state-conditioned controller on Qwen3.6-35B.
At the post-generation/pre-execution boundary,
the controller detects a drafted response that
exceeds its length limit and selects an intervention
based on the agent's tool-use state.
This local intervention reduces total constraint
violations by $11.6\%$ on training episodes and
$8.8\%$ on test episodes, including reductions
in some untargeted constraint classes.

\paragraph{Why intervention frequency matters.}
More frequent intervention does not necessarily
produce a better runtime policy. On the training set,
limiting each controller branch to one activation per
episode removes $188$ response-length violations
while introducing $23$ redundant identical tool
calls. Intervening on every eligible turn removes
$326$ violations but introduces $409$ redundant calls.
Thus, the additional violation reduction comes
with substantially greater execution overhead.

The experiment illustrates an important feature of
decision-local optimization: intervention policies
must be evaluated by their downstream consequences,
not merely by the number of local violations they
prevent. Task solve rate and perfect solve rate
remain unchanged in this ablation, so the results
demonstrate selective constraint mitigation rather
than complete constraint enforcement or improved
end-to-end task success. They motivate extending
the optimization objective to account jointly for
task reward, constraint violations, and intervention
cost. The full results and controller specification
appear in Appendix~\ref{app:cctu}.

\subsection{Autonomous Discovery and Human Guidance}
\label{sec:autonomy}

We investigate whether \anchoropt can autonomously identify
consequential runtime decisions and construct effective local
controllers. Our BFCL study includes a human-guided progression,
in which an author proposes conditions and interventions from
residual trajectories, and a blind autonomous progression,
in which the learner receives no prior controller identities,
signals, policies, or reported gains. Both progressions yield
improvements, with the human-guided progression achieving a
larger training gain. Their distinct evaluation results are
reported in Appendix~\ref{app:autonomy}.

\paragraph{Different failure mechanisms discovered.}
Human-guided search identified a broad range of failures,
including capacity limitations, missing or duplicate
identifiers, destructive operations, and weak retrieval
similarity. Many of these conditions correspond to
explicit errors or recognizable execution patterns.
The autonomous learner independently discovered a
thin-retrieval-content condition, which arises when
a tool call succeeds but returns insufficient evidence
for the downstream task. It learned to invoke an
existing cross-container merge selectively, addressing
a failure that produces no explicit tool error.

The autonomous learner also rediscovered an archived
no-tool-call controller without being given its original
condition or intervention. These results illustrate
partly overlapping but distinct discovery paths:
human-guided search explored a broader collection of
failure mechanisms, while autonomous search independently
recovered useful controller structures and identified a
condition based on the quality of a successful operation.
The thin-content condition is related to the
human-guided weak-similarity condition, rather than
an entirely unprecedented failure category.

\paragraph{Human--AI collaboration and deployment.}
At the present stage, the two approaches are complementary.
An optimization model can repeatedly analyze residual
trajectories, propose local controllers, and evaluate
alternatives against the evolving incumbent. Human
guidance remains valuable for interpreting unexpected
results, identifying missing adapter capabilities, and
distinguishing ineffective interventions from controllers
that never executed. Our audits uncovered boundary
mismatches, unavailable signals, and unsupported actions
that could otherwise appear as unsuccessful policy
proposals.

Crucially, this collaboration need not increase the cost
of every subsequent agent execution. In our heterogeneous
BFCL setting, Claude Opus supports failure attribution
and controller proposal for Granite 4.1-8B. Once the
controllers are learned and installed, the optimization
model is no longer required during ordinary inference:
the runtime evaluates their conditions and dispatches
interventions around the fixed Granite host. Depending on the
application's execution volume, cost structure, and
stability of its failure distribution, this separation
may make frontier-model-assisted optimization attractive
even when deploying the frontier model for every agent
interaction would be impractical.

\section{Discussion and Conclusion}
\label{sec:discussion}

\anchoropt offers a structured approach to agent harness
optimization by treating consequential runtime decisions
as the units of optimization and deployment. Boundary-conditioned
feasibility, alternating signal--policy search, and
residual-driven sequential portfolio construction decompose
runtime-control optimization into smaller, executable decision
problems evaluated by downstream task performance.

Across agent benchmarks, learned controllers improve task
success on several hosts and, in a repeated-execution study,
reliability. At common token budgets, \anchoropt achieves
higher TRAIN+DEV success in five of six comparisons; frozen
composition with GEPA shows further test gains on two
hosts, though neither result establishes uniform superiority.
A focused constraint-mitigation ablation illustrates the need
to weigh intervention costs alongside local benefits.
Human-guided and autonomous discovery identify partly
distinct failure mechanisms.

\anchoropt optimizes runtime control within an
existing harness rather than redesigning its
underlying architecture, such as memory systems,
agent orchestration, or the agent loop itself.
The structured controller space also limits
expressiveness, and sequential optimization may
miss beneficial joint modifications. Empirical
acceptance does not guarantee safety or generalization; adaptive selection requires an
untouched final evaluation. Some cross-method BFCL results
use different native configurations, and autonomous discovery
remains constrained by the adapter's available signals and
actions.

An important practical consequence is the separation of
optimization from deployment: a stronger model can assist
controller discovery offline, while the accepted portfolio
runs around a fixed host without that model at inference time.
Beyond initial deployment, agents must evolve as host models,
workflows, and task distributions change. Each controller exposes
an interpretable activation condition, intervention boundary,
and action, making individual behavioral corrections amenable
to inspection, revalidation, or retirement. Our cross-host
results demonstrate reuse without relearning in some settings,
while showing that a compatible interface alone does not
ensure benefit. Systematic portfolio maintenance under model
and environment drift remains future work.



\bibliography{neurips_2026}
\bibliographystyle{iclr2027_conference}

\appendix

\section{Implementation of AnchorOpt}
\label{app:method_details}

This appendix specifies how the boundary-conditioned controller space in
Section~\ref{sec:framework} is implemented. The current harness is
$H=H_0\oplus\mathcal P$, and a candidate controller is
$A=(\ell,\phi,\mu)$. The pseudocode below describes the general optimization
procedure; the experimental sections distinguish complete portfolios from
focused single-controller studies.

\subsection{Formal Objective and Feasible Controller Space}
\label{app:formal_objective}

Let $H_0$ denote the native harness for a fixed host model.
An execution generates a trajectory $\tau$ with realized
task reward $R(\tau)$. A portfolio
$\mathcal P=(A_1,\ldots,A_K)$ is an ordered collection
of local controllers, with $H_0\oplus\mathcal P$
denoting the resulting execution system. Let
$\mathfrak P(H_0)$ be the set of mechanically admissible
controller portfolios. The portfolio optimization problem is
\begin{equation}
\max_{\mathcal P\in\mathfrak P(H_0)}
J(\mathcal P),\qquad
J(\mathcal P)=
\mathbb E_{\tau\sim H_0\oplus\mathcal P}
[R(\tau)],
\label{eq:global}
\end{equation}
subject to applicable safety and resource constraints.
The expectation is over the task distribution and
stochastic execution under the installed portfolio.
Our experiments primarily use task success as reward;
latency, execution cost, and intervention frequency
can also enter the objective
(Appendix~\ref{app:objectives}).

Let $H$ denote the current harness, including previously
installed controllers, and let $\mathcal L(H)$ be its
exposed runtime decision boundaries. At boundary
$\ell\in\mathcal L(H)$, let $\mathcal O_\ell^H$
denote the set of possible local observations,
containing only information available when control
is exercised. For a realized observation
$o\in\mathcal O_\ell^H$, let $\mathcal U_\ell^H(o)$
denote the set of executable runtime actions.
Thus, selecting a boundary jointly restricts
what a controller can observe and what it can
still change.

Let $\Phi_\ell$ denote the currently available
signal extractors at boundary $\ell$.
Collect these families as
$\Phi=\{\Phi_\ell\}_{\ell\in\mathcal L(H)}$.
The feasible local controller space is
\begin{equation}
\mathcal C_\ell(H,\Phi)=
\left\{
(\ell,\phi,\mu):
\begin{array}{l}
\phi\in\Phi_\ell,\quad
\mu(\phi(o))\in\mathcal U_\ell^H(o),
\quad \forall o\in\mathcal O_\ell^H
\end{array}
\right\}.
\label{eq:feasible}
\end{equation}
This restricts search to feasible local controllers,
eliminating invalid observation--action combinations
before empirical evaluation.

\subsection{Adapter Contract and Executed Interventions}
\label{app:adapter}

The environment adapter exposes the boundary types $\mathcal L(H)$,
locally available observations $\mathcal O_\ell^H$, and executable actions
$\mathcal U_\ell^H(o)$. A boundary type can recur at multiple points in an
execution. A controller may use current context, persistent state, a proposed
call, or a realized tool result only when that information exists at its
declared boundary; in particular, an upstream controller cannot read a future
tool error. Signals may combine structured metadata, text, history, and
estimated quantities, provided their inputs are locally observable.

The adapter implements five operator classes. \noop continues native
execution; \reprompt requests a new host-model response with feedback;
\suppress prevents a pending call; \substitute replaces a pending call or
its arguments; and \transform modifies admissible context, observations,
or persistent state passed downstream. A completed call cannot be undone by
later suppression or substitution. The adapter must check the availability of
the requested action at the declared boundary and fall back to \noop when no
permitted intervention applies. Installed controllers execute in portfolio
order, with adapter-defined conflict resolution when more than one applies.

The runtime, rather than the host model, evaluates the condition and
dispatches the action. This guarantees that an executable intervention is
issued when its condition holds; it does \emph{not} guarantee that the host
complies with a natural-language \reprompt. The optimization model can
propose a controller offline without participating in ordinary execution of
the accepted portfolio.

\paragraph{Adapter implementation and scope.}
The authors developed the adapters with coding-agent assistance. The BFCL
adapter and integration code comprise approximately 3.3K lines; AppWorld uses approximately 1.9K lines. BFCL exposes tool calls,
container identity, retrieval results and similarity, capacity, and error
signals. AppWorld exposes proposed code and API targets, execution results,
errors, and pagination indicators. Both bind the available operators to
executable interventions at their respective decision boundaries.

BFCL's native memory tools include insertion, retrieval, removal, and clear.
Cross-container retrieval merge and capacity recovery were implemented as
additional mechanisms composed from these tools; they are not native
benchmark operations or mechanisms synthesized by \anchoropt. The adapter
specifies executable capabilities, while the learned controller (also called
an \emph{anchor}) specifies their conditional deployment. We use
\emph{operator} for the intervention type and \emph{executor} for its
concrete implementation.

\paragraph{Integration overhead.}
Unlike global prompt optimization, local control requires instrumentation
inside the agent loop. Some of our integration effort reflects benchmark
runtimes whose agent loops are embedded in specialized evaluators and
sandboxes. Modular agent runtimes such as Pi, which expose lifecycle and
tool-call hooks\footnote{\url{https://pi.dev/docs/latest/extensions}}, may
allow lighter adapters, although we have not evaluated that integration.
Common signal-handling and action-grounding code can also migrate into the
shared core; automated adapter construction and verification remain future
work.

\subsection{Candidate Evaluation and Acceptance}
\label{app:acceptance}

A failure attributor identifies candidate consequential boundaries from
residual trajectories under the \emph{current} incumbent. Its hypotheses
focus search; they do not establish that a repair works. Proposal,
executability, actual non-\noop intervention, and downstream success are
separate observations. For each evaluated candidate, we record its declared
boundary, signal, and action; whether the condition is eligible; whether the
action executes; and gains and regressions against the current portfolio.

The promotion quantity is the whole-corpus marginal value
$\widehat\Delta_d(A\mid\mathcal P_k)$ from Eq.~\eqref{eq:marginal},
computed against the incumbent on the same evaluation tasks. Trigger-filtered
outcomes are useful for diagnosing the mechanism, but are not a substitute for
whole-corpus evaluation: changed state can affect later episodes or decisions
without an additional firing at the affected point. Promotion also requires
execution validity and prespecified resource checks. Candidate selection uses
TRAIN and, where applicable, DEV. Final TEST evaluation uses a frozen portfolio.

\paragraph{Acceptance and evaluation variability.}
A candidate must improve net task success on
TRAIN and maintain or improve it on DEV relative to the incumbent, using
the TRAIN and DEV slices for the targeted backend. For Gemma and MiniMax, we
average five evaluations per candidate to reduce run-to-run variability in these
estimates. 

In a Granite 4.2-8B recursive-summary ablation on BFCL, two individually rejected
controllers jointly increased TRAIN success from $33/76$ to $41/76$.
DEV success fell from $23/33$ to $22/33$ on the recursive-summary slice
of the 92 DEV queries, so the pair failed the DEV gate. This illustrates
the trade-off of a strict DEV gate: it prevents observed DEV regressions
at the cost of rejecting some combinations with complementary TRAIN gains.

If an intervention begins after a reusable trajectory prefix, an evaluator
may cache that prefix only if the candidate cannot affect it and the complete
resumption state can be restored. Otherwise, the candidate is executed under
its own harness. An upstream persistent-state change can alter the entire
continuation, including opportunities for later controllers to fire.

\subsection{Full Optimization Procedure}
\label{app:full_algorithm}

Let $\mathcal T$ be trajectories under the incumbent, $\mathcal F$ its
diagnosed residual failures with supporting evidence, and
$\mathcal L_c\subseteq\mathcal L(H)$ the consequential boundaries localized
from those failures. The policy search proposes a set $\mathcal A_c$ of
feasible controllers from $\mathcal C_\ell(H,\Phi)$ at these boundaries.
\textsc{EvaluateAndSelect} returns an accepted controller $A^*$ or
$\varnothing$ when no evaluated candidate meets the promotion criteria.
The budget $B$ bounds optimization effort; the reported experimental arms
use different budgets and portfolio sizes as identified in their protocols.

\begin{algorithm}[t]
\caption{\anchoropt: residual-driven optimization}
\label{alg:anchoropt}
\begin{algorithmic}[1]
\Require Native harness $H_0$, initial signals $\Phi_0$, budget $B$
\State $\mathcal P\gets\emptyset$, $\Phi\gets\Phi_0$
\State $\mathcal T\gets\Call{Execute}{H_0}$
\While{budget remains}
  \State $H\gets H_0\oplus\mathcal P$
  \State $\mathcal F\gets\Call{DiagnoseResiduals}{\mathcal T}$
  \If{$\Call{Stop}{\mathcal F}$}
    \State \Return $\mathcal P$
  \EndIf
  \State $\mathcal L_c\gets\Call{ConsequentialBoundaries}{\mathcal F,H}$
  \State $\mathcal A_c\gets\Call{SearchFeasiblePolicies}{\mathcal L_c,\Phi,H}$
    \Comment{Fix $\Phi$}
  \State $A^*\gets\Call{EvaluateAndSelect}{\mathcal A_c,H}$
  \If{$A^*\neq\varnothing$}
    \State $\mathcal P\gets\mathcal P\oplus A^*$
    \State $\mathcal T\gets\Call{Execute}{H_0\oplus\mathcal P}$
    \State \textbf{continue} \Comment{Re-mine residuals}
  \EndIf
  \If{budget exhausted}
    \State \Return $\mathcal P$
  \EndIf
  \State $\Phi'\gets\Call{ExpandSignals}{\mathcal F,\mathcal L_c,\Phi}$
    \Comment{Fix $\mathcal P$}
  \If{$\Phi'=\Phi$}
    \State \Return $\mathcal P$
  \EndIf
  \State $\Phi\gets\Phi'$
\EndWhile
\State \Return $\mathcal P$
\end{algorithmic}
\end{algorithm}

Search under a fixed signal representation can accept multiple controllers
before representation expansion. After each acceptance, the portfolio changes,
trajectories are regenerated, and residual failures are re-mined. Changing the
runtime boundary and enriching a signal at the same boundary are distinct
operations: the former changes observable information and feasible actions,
whereas the latter changes the representations searched within that space.

\subsection{Richer Signals, Policies, and Objectives}
\label{app:bfcl_rich_signals}
\label{app:objectives}

The interface is not restricted to one Boolean rule per failure type. For
example, the condition
$\texttt{backend=rec\_sum}\wedge
\texttt{error\_kind=blob\_would\_overflow}$ is a conjunction within one
signal representation. Contextual and textual estimates could also be
combined, as in the decision-centric formulation of
Sun~\citep{sun2026decisioncentric}:
\begin{equation}
\widehat s_{\alpha}(o)=
\alpha s_{\mathrm{context}}(o)+(1-\alpha)s_{\mathrm{text}}(o),
\qquad \alpha\in[0,1].
\label{eq:bfcl_composite_example}
\end{equation}
Given such a signal, the policy could choose an available recovery action
only when $\texttt{backend=vector}$ and
$\widehat s_{\alpha}(o)<\theta$, and choose \noop otherwise.
Signal construction and policy-parameter search are separate optimization
operations. This equation illustrates an admissible extension, not an
additional accepted controller in the reported BFCL results.

The reported task-performance experiments primarily optimize success.
Constraint violations, intervention frequency, latency, or tool/model cost
can instead enter the objective or acceptance constraints. The focused CCTU
study in Appendix~\ref{app:cctu} illustrates why minimizing a local
violation count alone is insufficient to establish improved task utility.

\section{Experimental Setup and Baseline Protocols}
\label{app:experiments}
\label{app:experimental_setup}

\subsection{Benchmarks, Measures, and Splits}
\label{app:bfcl_table_provenance}

\paragraph{BFCL v4 Agent Memory.}
We use strict task success: an episode must satisfy the benchmark's official
validity requirements without an exception. The three memory backends are
key--value, recursive-summary, and vector.

We report each method's improvement relative to its corresponding native harness ($H_0$). The Granite models and Gemma experiments share the same split of 211 TRAIN, 92 DEV (303 TRAIN+DEV), and 84 TEST queries. MiniMax and Qwen use different splits, but methods compared on each host are evaluated on matching queries, ensuring within-host comparability. All gains are measured against the corresponding recorded $H_0$.
Table~\ref{tab:bfcl_primary} reports five matched TEST executions for Gemma
$H_0$ and \anchoropt (Table~\ref{tab:gemma_test_repetitions}) and one
execution per configuration for other scores.

The cross-host portability study uses identical query IDs across all four target hosts, including MiniMax and Qwen. Table~\ref{tab:portability} reports the matched controls for that study. For Gemma TEST, both tables use the same native-harness mean. TEST queries are never used for controller discovery or selection.

\paragraph{AppWorld.}
Each evaluation pass contains $90$ tasks arranged in $30$ scenarios. We
report task-goal completion (TGC): the fraction of individual tasks whose
goals pass the benchmark's programmatic checks. Scenario-goal completion
(SGC) requires all tasks in a scenario to succeed and is therefore a
different, less granular estimand. The present results do not establish an
SGC improvement; the main table reports TGC throughout.

For AppWorld, we report each method's improvement relative
to its corresponding native harness under the recorded
evaluation protocol. MiniMax \anchoropt achieves
$60.6\%$ test success against its $55.2\%$ native
reference, while GEPA and Self-Harness use a separately
pooled $54.4\%$ reference. Granite improves from
$26.7\%$ to $30.0\%$ on test tasks.
For Qwen, \anchoropt retains $H_0$.

\paragraph{Other studies.}
The $\tau$-bench experiment uses the official airline, retail, and telecom
train/test splits (respectively $30/20$, $74/40$, and $74/40$ tasks), with
repeated executions to compute $\mathrm{pass}^k$. The CCTU ablation uses
Qwen3.6-35B, $140$ training and $60$ test tasks, each evaluated twice,
with a single state-conditioned controller. CCTU violations are counted from
validator outputs; task accuracy, solve rate (SR), and perfect solve rate
(PSR) are separate outcomes.

\subsection{What the Baselines Change and How Their Results Are Read}
\label{app:selfharness}

GEPA optimizes a shared instruction/preamble surface, selecting a prompt
using its internal validation criterion. A selected prompt can contain
backend-specific instructions, but the preamble is injected globally and
its effect is mediated by host-model behavior. ``$H_0$ returned'' denotes
selection of the original prompt. Self-Harness searches a broader space of
source-level harness edits, potentially including conditional behavior, and
uses its own proposal and promotion pathway. ``$H_0$ retained'' denotes
that no candidate change was deployed; it need not mean that a zero-effect
candidate was measured. \anchoropt proposes explicitly located,
executable local controllers and evaluates their marginal value against
its evolving incumbent.

The selection rules also affect how outcomes are read. GEPA deploys the
prompt chosen on its internal validation criterion; a negative change on a
subsequent test evaluation is not automatically screened out. By
contrast, Self-Harness and \anchoropt may retain the incumbent after a
candidate fails their respective promotion checks. Thus, ``$H_0$
retained'' can mean either that no deployable candidate was found or that
an evaluated candidate was rejected; it is not a measured zero treatment
effect or a direct measure of proposal quality. Selection surfaces and
promotion criteria differ across the reported campaigns and are not
interchangeable.

Tables~\ref{tab:bfcl_primary} and~\ref{tab:appworld_primary} summarize the
reported outcomes but should not be interpreted as fully paired,
identically initialized four-way experiments in every row. In particular,
Granite BFCL methods have separately recorded native harness configurations
and training surfaces; comparing their absolute test percentages does
not isolate a method-only treatment effect. MiniMax AppWorld native values
also differ with the number of pooled baseline passes. We retain the main
paper's results and present method-specific changes relative to each
recorded native reference, rather than importing figures from older,
separate campaigns.

\subsection{Evaluation and Measurement Qualifications}

The TEST queries are never used for anchor discovery
or selection; final portfolios are evaluated only after freezing.
Granite evaluations were reproducible under greedy decoding.
For Gemma and MiniMax, controller selection averages five
repetitions to mitigate inference variability. 

Controllers are promoted on their specified selection surfaces, followed
by frozen test evaluation where available. A development slice used
for acceptance is not an independent test, and rejected or unexecuted
candidates do not establish a measured null. On AppWorld and $\tau$-bench,
identical configurations can vary across executions even when the model
temperature is zero; the number of baseline and treatment passes therefore
matters to the precision of small differences. In interpreting a local
controller, we separate its firing and actual action execution from the
whole-task result, and do not use a trigger-filtered gain in place of
test task success.

\subsection{Optimization Cost and Deployment Overhead}
\label{app:cost_comparison}

\paragraph{Full-run optimization cost.}
We count student-model and optimization-model input and output
tokens spent proposing and evaluating candidates until each
final portfolio is frozen. The accounting excludes initial
native-harness evaluation, final test scoring, smoke tests,
infrastructure-lost work where separately identifiable, and
earlier abandoned attempts. The totals reflect actual
completed search procedures, including repeated candidate
evaluation where used; tokens are a shared
accounting unit, not an identical hardware-cost measure across
hosts. Table~\ref{tab:bfcl_full_cost} reports full-run costs
alongside final test accuracy.

\begin{table}[t]
\centering
\small
\setlength{\tabcolsep}{5pt}
\renewcommand{\arraystretch}{1.12}
\begin{tabular}{@{}llrrr@{}}
\toprule
Host & Method & $H_0$ (\%) & TEST (\%) & Opt. tokens \\
\midrule
Granite 4.2-8B & \anchoropt & 19.0 & \textbf{28.6} & 337.7M \\
 & GEPA & 19.0 & 19.0 & 442.7M \\
 & Self-Harness & 19.0 & 19.0 & 94.1M \\
\addlinespace[2pt]
Granite 4.2-30B & \anchoropt & 25.0 & 34.5 & 585.9M \\
 & GEPA & 25.0 & 35.7 & 457.6M \\
 & Self-Harness & 25.0 & \textbf{38.1} & 237.1M \\
\addlinespace[2pt]
Gemma 4 12B & \anchoropt & 14.3 & 32.7 & 778.1M \\
 & GEPA & 14.3 & 25.6 & 257.4M \\
 & Self-Harness & 14.3 & 16.7 & 135.0M \\
\bottomrule
\end{tabular}
\caption{BFCL full-run optimization tokens (student plus optimizer)
and test success. Gemma scores use the archived evaluations for
this cost study, averaging two TEST executions where available.
Self-Harness uses one.
The Granite 4.2-30B GEPA token count is estimated from
deduplicated server logs and includes inseparable interrupted work.}
\label{tab:bfcl_full_cost}
\end{table}

\paragraph{Evaluation repetitions and normalized cost.}
For models like Gemma and MiniMax, which exhibit greater run-to-run variability,
\anchoropt evaluates candidates over five repetitions, versus
one for greedily decoded Granite. We retain the baselines' default
repetition settings: two for Self-Harness and one for GEPA.
These differences contribute substantially to Gemma's
full-run costs. As a sensitivity analysis, normalizing
repeated evaluations to one repetition while retaining fixed
optimization overhead gives approximately $67.5$M, $157$M,
and $257$M tokens for Self-Harness, \anchoropt, and GEPA,
respectively. These are cost-equivalent estimates, not
rerun searches with identical selection outcomes.
Across the six BFCL hosts in Table~\ref{tab:bfcl_primary}
(three original and three additional), Self-Harness yields
deployed improvements on two; the other four retain $H_0$
or have an ineffective modification. Lower token expenditure
therefore does not necessarily yield effective harness changes.

\paragraph{Comparison at a common optimization budget.}
For each pair, we take the smaller method's total
optimization-token budget and identify the other method's
recorded incumbent by that cutoff. The resulting
TRAIN+DEV success rates, expressed as percentages, are
shown in Table~\ref{tab:bfcl_common_tokens}.
These are selection-stage comparisons, not test
measurements of the intermediate portfolios; no test
score was used to choose a budget cutoff or incumbent.
For Granite 4.2-30B GEPA, the estimated budget is close
to \anchoropt's round-8 cost (457.2M tokens); its preceding
incumbent scores 48.5\%, versus 48.8\% at round 8.

\begin{table}[t]
\centering
\small
\setlength{\tabcolsep}{4pt}
\renewcommand{\arraystretch}{1.12}
\begin{tabular}{@{}llrrrr@{}}
\toprule
Host & Comparator & Budget & $H_0$ & \anchoropt & Comparator \\
 & & (M tokens) & (\%) & (\%) & (\%) \\
\midrule
Granite 4.2-8B & GEPA & 337.7 & 38.9 & \textbf{49.8} & 38.9 \\
 & Self-Harness & 94.1 & 38.9 & \textbf{47.9} & 38.9 \\
\addlinespace[2pt]
Granite 4.2-30B & GEPA & 457.6 & 35.6 & \textbf{48.8} & 47.9 \\
 & Self-Harness & 237.1 & 35.6 & 42.9 & \textbf{48.2} \\
\addlinespace[2pt]
Gemma 4 12B & GEPA & 257.4 & 25.4 & \textbf{45.4} & 39.1 \\
 & Self-Harness & 135.0 & 25.4 & \textbf{45.4} & 29.0 \\
\bottomrule
\end{tabular}
\caption{TRAIN+DEV success at a common within-host
optimization-token budget, using archived incumbents.
 \anchoropt uses five
candidate-evaluation repetitions on fixed stores,
Self-Harness uses two on freshly built stores, and GEPA
uses one during search.}
\label{tab:bfcl_common_tokens}
\end{table}

\paragraph{Deployment inference cost.}
The optimization model is not needed to run the learned
controllers. Their activation checks use local runtime
signals, issue no model calls, and take approximately
$4\,\mu$s per decision in our microbenchmark. Additional
inference comes from subsequent host-model actions, such
as retrieval and verification, when an intervention fires.
Table~\ref{tab:bfcl_serving_cost} measures model calls and
input tokens per test question.

\begin{table}[t]
\centering
\small
\setlength{\tabcolsep}{5pt}
\renewcommand{\arraystretch}{1.12}
\begin{tabular}{@{}llrrr@{}}
\toprule
Host & Method & Success (\%) & Calls / query & Input tok. / query \\
\midrule
Granite 4.2-8B & $H_0$ / GEPA & 19.0 & 1.61 & 5.1k \\
 & \anchoropt & \textbf{28.6} & 3.17 & 10.8k \\
\addlinespace[2pt]
Granite 4.2-30B & $H_0$ & 25.0 & 3.08 & 10.4k \\
 & GEPA & 35.7 & 3.45 & 14.6k \\
 & Self-Harness & \textbf{38.1} & 3.93 & 16.7k \\
 & \anchoropt & 34.5 & 5.20 & 24.7k \\
\addlinespace[2pt]
Gemma 4 12B & $H_0$ & 14.3 & 1.13 & 3.8k \\
 & GEPA & 25.6 & 1.58 & 6.3k \\
 & \anchoropt & 32.7 & 2.67 & 10.2k \\
\bottomrule
\end{tabular}
\caption{Query-time inference cost on 84 TEST
BFCL questions. Gemma success rates average two archived TEST
executions where available. Its cost figures refer to one recorded
execution per configuration.}
\label{tab:bfcl_serving_cost}
\end{table}

On Granite 4.2-8B, \anchoropt scores $9.5$ percentage points
higher than GEPA and uses about $1.6$ more model calls per question.
On Gemma, \anchoropt uses about $1.1$ more calls per question
than GEPA in the recorded execution.
On Granite 4.2-30B, GEPA
achieves slightly higher test success than \anchoropt
(35.7\% versus 34.5\%) with fewer calls (3.45 versus 5.20).
Query-time cost increases more sharply than the cost of
the complete BFCL workflow,
which also includes processing earlier conversations into
persistent memory. Across these three hosts, including
that earlier work yields a measured $18$--$43\%$ increase
in total input tokens for \anchoropt relative to $H_0$.
On Granite 4.2-30B, Self-Harness has lower query-time cost
than \anchoropt but raises full-workflow input tokens by
$135\%$, compared with $43\%$ for \anchoropt, because its
instructions recur while earlier conversations are processed.
GEPA's estimated full-workflow input-token increase on this
host is 77\% relative to $H_0$.
These workload-specific ratios depend on how many later
queries reuse previously constructed memory; the $4\,\mu$s
check time should not be confused with end-to-end response
latency, which also includes extra model calls.

\section{BFCL: Runtime Mechanisms, Complementarity, and Portability}
\label{app:bfcl_mechanisms}

\subsection{Backend Heterogeneity Under a Shared Prompt}
\label{app:gepa}

The Qwen GEPA experiment makes the distinction between aggregate and
backend-level improvement concrete. Its selected preamble identifies the
backend, recommends backend-specific retrieval, and requests verification
of tool results; it is not a backend-agnostic instruction. Nonetheless,
it is applied as one shared prompt rather than dispatched at selected
runtime boundaries. On the $211$-case training evaluation, aggregate
success is nearly unchanged ($84\to83$), while the backend changes have
different signs:

\begin{table}[t]
\centering
\small
\begin{tabular}{lrrr}
\toprule
BFCL backend & Native & GEPA & Net cases \\
\midrule
Key--value & $26/73$ & $13/73$ & $-13$ \\
Recursive-summary & $41/76$ & $51/76$ & $+10$ \\
Vector & $17/62$ & $19/62$ & $+2$ \\
\bottomrule
\end{tabular}
\caption{Qwen BFCL training results under the shared GEPA preamble.
The near-zero aggregate change conceals backend-specific gains and losses;
this table is not the frozen test comparison.}
\label{tab:bfcl_gepa_backend}
\end{table}

On the frozen test split, the corresponding backend outcomes are
key--value $3/24\to2/24$, recursive-summary $7/20\to17/20$, and vector
$6/40\to11/40$. The overall test result, $19.1\%\to35.7\%$, is
reported in Table~\ref{tab:bfcl_primary}. These observations motivate
state-specific intervention rather than implying that global prompt
optimization is ineffective or that backend-specific instructions cannot
be written into a global prompt.

\subsection{Examples of Located, Conditional Control}

Table~\ref{tab:bfcl_controller_examples} illustrates the
location--signal--action structure. Conditions must use information visible
at the specified boundary; the action must be executable there. The
examples describe observed controller structures rather than a claim that
the same policy transfers unchanged across all hosts and memory backends.

\begin{table}[t]
\centering
\small
\setlength{\tabcolsep}{4pt}
\begin{tabular}{p{0.17\linewidth}p{0.28\linewidth}p{0.24\linewidth}p{0.22\linewidth}}
\toprule
Example & Local condition & Boundary & Intervention \\
\midrule
Vector no-tool-call & Vector query without a tool call & Query / pre-execution & Targeted \reprompt \\
Key--value capacity & Rejected or capacity-blocked write, with available recovery state & Compatible capacity-recovery gate & Re-address or recover the write \\
Granite thin-content & Successful vector retrieval returns insufficient usable content & Post-execution & Selective cross-container merge \\
\bottomrule
\end{tabular}
\caption{Illustrative BFCL conditional controllers. Exact signal
implementations and executable actions depend on the adapter and host.}
\label{tab:bfcl_controller_examples}
\end{table}

\paragraph{The activation condition is part of the learned decision.}
In the MiniMax BFCL controller-screening comparisons, the same read-side
recovery instruction was accepted with its vector-memory condition (A1)
but rejected under a key--value condition (K2). Conversely, the
capacity-recovery instruction was accepted for key--value memory (K1)
but rejected with a vector-memory condition (V3). These comparisons
hold intervention text fixed while changing the targeted backend; they
are screening outcomes on different eligible populations, not an
independent test experiment that isolates the condition's causal
effect. They illustrate why a local intervention cannot be validated
by optimizing its text without its activation condition.

\subsection{Backward Localization and Signal Expansion in BFCL}
\label{app:bfcl_backward_signal}

\paragraph{Locating the consequential decision.}
An incorrect final answer can arise from different earlier decisions,
which call for interventions at different boundaries. For example, a
fact missing at retrieval may never have entered memory because an
earlier key--value write was rejected at capacity. Recovery must then
address the write or its available capacity-recovery action, using
information observable at that boundary; changing only the later
retrieval response cannot create the missing stored fact. In the
Granite thin-content example in
Table~\ref{tab:bfcl_controller_examples}, the retrieval itself
succeeds, but its returned content is insufficient for answering.
The learner instead identifies a post-execution decision where an
existing cross-container merge can be dispatched before the answer.
In its accepted round, this thin-content controller adds three
successful training tasks and two successful vector-development tasks,
without observed paired losses; execution records confirm additional
merges in treatment. The development slice participated in selection
and is not a separate frozen test. Unlike an error-code trigger, this
condition evaluates the adequacy of a successful retrieval.
These examples illustrate why failure visibility does not by itself
specify the intervention boundary. The proposed boundary and action
still require execution and downstream evaluation; an earlier
capacity-recovery prototype triggered but requested an action
unavailable at its declared boundary, so its apparent null was not
a test of an executed repair.

\paragraph{Expanding signals after policy search stalls.}
The human-guided progression in Table~\ref{tab:curated_progression}
records an explicit representation-expansion step. After capacity,
missing-identifier, and duplicate-identifier interventions, the
incumbent reaches $38.61\%$ training and $22.62\%$ development
success at T3. At T4, no policy over the then-available signals
passes the acceptance checks; the controller portfolio and both
scores remain unchanged while the signal representation is expanded.
Subsequent rounds include no-tool-call recovery (T5: $42.24\%$ train,
$26.19\%$ development) and eventually a weak-retrieval condition
(T9: $52.48\%$ train, $48.81\%$ development). These are sequential
incumbent scores, not isolated causal effects of signal expansion.
T4 belongs to the human-guided progression; the separate blind
autonomous results do not establish that the learner independently
performed this same expansion step.

\subsection{Complementarity with GEPA}
\label{app:minimax_composition}

We distinguish two questions: whether independently
optimized, \emph{frozen} GEPA and \anchoropt portfolios
compose, and whether a local controller can address
residual failures under an existing GEPA prompt.
The former is tested on Granite, Gemma, and other hosts;
the latter is examined through focused MiniMax studies.

\paragraph{Frozen-portfolio composition: protocol.}
For each host, we install the selected GEPA preamble
alongside a previously learned \anchoropt portfolio,
without re-mining failures, changing controllers, or
selecting on the composed outcomes. On Granite 4.2-30B,
the portfolio contains 11 controllers: two key--value,
six vector, and three recursive-summary. Key--value
controllers act only at query time, allowing the
composed arm to reuse GEPA's memory store; vector and
recursive-summary include upstream controllers and
therefore rebuild their stores under the GEPA preamble.
All six composed runs pass execution and integrity checks.
On Gemma 4 12B, all six controllers are query-time
(three key--value, three vector), so the composed arm
reuses the GEPA-built stores, with four valid runs.
Each composition uses one execution per split; native,
GEPA-only, and \anchoropt-only results are archived
references, not reruns.

\paragraph{Granite 4.2-30B: overlap and residual gains.}
On TRAIN+DEV, $H_0$, GEPA, \anchoropt, and their
combination solve $108$, $145$, $148$, and $150$ of
$303$ queries. On the test set, the respective scores
are $21$, $30$, $29$, and $36$ of $84$. The combined
test result is $+6$ versus GEPA ($+11/-5$ paired
success changes, exact sign-test $p=0.21$), with a
paired-query bootstrap $95\%$ interval of $[-2,+14]$
cases. It is therefore an observed improvement, not
a statistically distinguishable incremental gain.

The interaction
$J_{\mathrm{both}}-J_{\mathrm{GEPA}}-
J_{\mathrm{AnchorOpt}}+J_{H_0}$ is $-35$ cases
on TRAIN+DEV (substantial overlap) and $-2$
on the test set (approximately additive in the observed
sample). The GEPA preamble changes the states in
which local rules operate: pre-execution controller
firings on TRAIN+DEV fall from $35$ to $0$ for
key--value, $43$ to $4$ for vector, and $61$ to
$15$ for recursive-summary. GEPA's instruction to
inspect memory before answering plausibly reduces
no-tool-call failures. Post-execution activity
persists, but these telemetry shifts alone do not
isolate the causal contribution of individual
controllers or construction-time changes.

\paragraph{Gemma 4 12B: frozen composition under variable execution.}
\label{app:gemma_composition}
On TRAIN+DEV, the native, GEPA-only,
\anchoropt-only, and composed configurations solve
$77$, $109$, $137$, and $133$ of $303$ queries.
On the test set, they solve $11$, $25$, $27$, and $38$
of $84$ queries. Thus, the combination is $+13$
test cases over GEPA (paired-query bootstrap
$95\%$ interval $[+7,+20]$) and $+11$ over
\anchoropt, despite falling four cases short of
\anchoropt on TRAIN+DEV. The observed additivity
interaction is $-36$ cases on TRAIN+DEV and $-3$
on the test set.

On the test set, six of the $11$ cases gained over
\anchoropt alone come from recursive-summary,
where GEPA operates but no \anchoropt controller is
installed; the $+13$ over GEPA comes from key--value
and vector. GEPA also shifts activation: Gemma's
key--value zero-call controller fires on $93/105$
native queries but on only $38/105$ with GEPA.
These findings are consistent with both distinct
backend contributions and overlapping query-time actions.
The comparison with GEPA holds constructed stores fixed,
not query-time sampling; comparison with \anchoropt
alone uses separately constructed stores.
Moreover, GEPA-only executions score $109$ and $128$
on TRAIN+DEV and $25$ and $18$ on the test set, while
\anchoropt-only scores $137/139$ and $27/28$.
These differences expose run-to-run variability not
captured by the single-block query bootstrap.

\paragraph{Other frozen-portfolio outcomes.}
MiniMax M2.5 gives mean test success of $30.0/84$
for GEPA and $33.2/84$ when its frozen \anchoropt
portfolio is added (five blocks; incremental
$+3.2$, paired-query interval $[-0.6,+7.0]$).
This store-matched comparison does not match
query-time sampling; a between-run comparison is
also consistent with no incremental gain.
On Sonnet, test means over three repetitions
are $69.0/84$ for GEPA and $69.3/84$ for the
combination (difference $+0.3$ cases; interval
$[-3.5,+4.1]$ cases). Thus, composition need
not improve an already strong global-prompt incumbent.
On Qwen3.6-35B, frozen composition scores $122/303$
versus GEPA's $123/303$, but $42/84$ versus $25/84$
on the test set. A subsequent store ablation indicates
that much of the test vector gain comes from
an upstream write-side controller, not simply a
fresh GEPA store. Given the different construction
paths and opposing split-level patterns, we treat
this as mechanism evidence rather than a clean
query-time incremental comparison.

\paragraph{MiniMax: overlapping versus distinct local mechanisms.}
In focused experiments, we freeze GEPA's prompt,
inspect remaining failures, and test candidate
local actions against that incumbent. A vector
read-side controller helps the unoptimized host,
but adds no net success to GEPA in a store-fixed
comparison ($29/104$ with or without the controller,
with verified firings), consistent with overlapping
retrieval-verification behavior. In contrast, a
key--value capacity controller addresses rejected
writes and adds nine successful cases on its targeted
backend against the frozen GEPA incumbent.

A separate exploratory vector \emph{write-side}
intervention acts on fact storage rather than retrieval.
In two fresh-build comparisons with fixed GEPA,
the combination moves $29/104\to47/104$ and
$25/104\to48/104$ ($+18$ and $+23$ cases).
A store audit finds more needed facts available
($34\to55$), consistent with changing what can
later be retrieved. In a separate native-host
comparison, increased fact availability alone did
not improve task success. This controller was not
part of the final accepted portfolio, and these
focused results are not frozen test portfolio
gains.

Together, the positive, overlapping, and near-null
results suggest a mechanism-dependent interaction:
local actions can address residual bottlenecks left
by a global prompt but may be redundant when both
methods alter the same stage of execution. They
motivate testing and, where appropriate, re-mining
controllers against the current incumbent rather
than assuming independently optimized components
will compose additively.

\subsection{Zero-Shot Cross-Host Portfolio Transfer}
\label{app:portability}

\paragraph{Protocol.}
The source is Granite 4.2-30B's frozen, autonomously learned
BFCL portfolio of 11 controllers, including two that act
at memory construction. We transfer the unchanged portfolio
onto four target hosts with compatible BFCL adapters; no
controller is edited, learned, or selected for a target.
All four targets use the same 303 TRAIN+DEV query IDs
(211 TRAIN and 92 DEV) and the same 84 test query IDs.
In particular, MiniMax M2.5 and Qwen3.6-35B use the
Granite-family split \emph{in this transfer experiment}.
This differs from Table~\ref{tab:bfcl_primary}, where
MiniMax and Qwen results come from their respective
model-specific controller-optimization campaigns and
partitions. The transfer-study $H_0$ values are matched
controls for this experiment. Table~\ref{tab:bfcl_primary} shares
the Gemma TEST control. The 303 queries
were also used to select the source portfolio,
so their outcomes measure host transfer rather than
unseen-query generalization. Separate evaluations use the
same 84 TEST queries never used for controller discovery
or selection. Write-side controllers require matched memory
construction. On TEST, Gemma and MiniMax each use five
blocks pairing the native harness and transferred portfolio.
For Gemma, these blocks also evaluate the Gemma-trained portfolio.
On each split, Granite and Qwen use one parity-verified native
result and two case-identical transfer executions.

For Gemma and MiniMax, TRAIN+DEV totals sum per-backend
means from October archives and same-day runs. In key--value,
vector, and recursive-summary order, native replicate counts
are $(7,3,4)$ for Gemma and $(7,2,4)$ for MiniMax, with
$(5,4,4)$ transfer replicates for each host. 

\paragraph{Results and uncertainty.}
Table~\ref{tab:portability} reports native performance and
percentage-point transfer gains. For Gemma and MiniMax,
the TRAIN+DEV intervals use replicate standard errors computed
within each backend. On 303 queries, Granite 4.2-8B gains
38 cases ($+49/-11$ paired, $p<10^{-6}$), Gemma 50.7
(95\% interval $[+42.1,+59.3]$), MiniMax 13.2
(interval $[+6.8,+19.7]$), and Qwen 8
($+24/-16$, $p=0.27$). On 84 test queries, Gemma
gains 16.0 ($[+12.6,+19.4]$, $+20/-0$ paired),
exceeding its own learned portfolio under the same protocol
(32.0 versus 25.2 correct cases). Granite 4.2-8B gains
4 ($+7/-3$, $p=0.34$), MiniMax 2.8 ($[-1.8,+7.4]$),
and Qwen 0 (27 to 27 correct, $+7/-7$, $p=1$);
none of these three test changes is statistically
conclusive.

\begin{table}[htbp]
\centering
\small
\setlength{\tabcolsep}{4pt}
\begin{tabular}{@{}lrrrrrr@{}}
\toprule
Correct out of 84 & Block 1 & Block 2 & Block 3 & Block 4 & Block 5
& Mean $\pm$ sample SD \\
\midrule
Native Gemma & 15 & 19 & 16 & 16 & 14 & $16.0 \pm 1.9$ \\
Gemma-trained \anchoropt & 29 & 25 & 27 & 25 & 20 & $25.2 \pm 3.3$ \\
Paired gain & $+14$ & $+6$ & $+11$ & $+9$ & $+6$ & $+9.2 \pm 3.4$ \\
\bottomrule
\end{tabular}
\caption{Gemma results across five matched blocks on the same 84 TEST queries.}
\label{tab:gemma_test_repetitions}
\end{table}

We further investigate Gemma's performance. Across the five blocks in Table~\ref{tab:gemma_test_repetitions}, Gemma's
own portfolio improved TEST success by an average of $11.0$ percentage
points (95\% paired $t$ interval across blocks $[+5.9,+16.0]$ percentage
points). Table~\ref{tab:bfcl_primary} reports the five-block means.
The composition study uses the original single execution ($27/84$).
The cost tables average that score with a second execution of the
same frozen portfolio ($28/84$).

\begin{table}[t]
\centering
\small
\setlength{\tabcolsep}{5pt}
\begin{tabular}{@{}lrrr@{}}
\toprule
Target & Key--value & Vector & Recursive-summary \\
\midrule
Granite 4.2-8B & $+16$ & $+19$ & $+3$ \\
Gemma 4 12B & $+14.6$ & $+42.3$ & $-6.2$ \\
MiniMax M2.5 & $+5.7$ & $+13.8$ & $-6.2$ \\
Qwen3.6-35B & $+1$ & $+9$ & $-2$ \\
\bottomrule
\end{tabular}
\caption{Net correct queries from transfer by BFCL backend on
303 TRAIN+DEV queries. Values for stochastic hosts are
replicate averages; these are not independent test gains.}
\label{tab:portability_backends}
\end{table}

\paragraph{Interpretation and limits.}
Table~\ref{tab:portability_backends} shows gains concentrated
in memory backends requiring explicit retrieval. For example,
on test episodes Gemma's native host answers without a
memory lookup in approximately 96\% of episodes, providing
opportunities for the transferred retrieval-oriented rules.
Qwen already issues tool calls in approximately 97--100\%
of its native episodes, so the same no-tool-call corrections
rarely apply. On Qwen's test split, key--value success
stays at $4/24$, vector falls $19/40\to17/40$, and
recursive-summary improves $4/20\to6/20$. Most vector
flips occur without a query-time controller activation and
are associated instead with memory construction. Recursive-
summary information can already be present in the answer
context; additional retrieval is then not necessarily beneficial. These associations are explanatory
diagnostics, not a causal decomposition of transfer outcomes.
Moreover, re-prompting adds inference overhead: on test
queries, average model calls per episode rise from 1.61 to
3.80 on Granite 4.2-8B and from 1.04 to 3.06 on Gemma.
For Gemma, the native TRAIN+DEV control here ($82.2/303$)
averages repeated constructions. Table~\ref{tab:bfcl_primary}
uses one TRAIN+DEV execution ($77/303$).
Qwen's portability controls (86/303 and 27/84) likewise
belong to its separate matched transfer protocol and must not
be conflated with the primary BFCL table's Qwen references.
The MiniMax 303 vector baseline includes earlier fresh
construction runs after same-day runs failed with transport
errors. Overall, the findings support conditional reuse,
not universal transfer or reduced lifecycle maintenance cost.

\section{Additional AppWorld and Reliability Results}

\subsection{AppWorld Controller Examples and Variability}
\label{app:appworld_details}

The accepted MiniMax and Granite controllers both intervene after
model generation and before execution of a proposed action. This boundary
allows them to inspect a proposed operation and select an executable
alternative before the agent commits to it. Table~\ref{tab:appworld_interventions}
summarizes the local interventions; screening comparisons concern individual
candidates and must not be added to the portfolio-level results.

\begin{table}[t]
\centering
\small
\setlength{\tabcolsep}{4pt}
\begin{tabular}{p{0.20\linewidth}p{0.34\linewidth}p{0.37\linewidth}}
\toprule
Host & Targeted proposed action & Intervention comparison \\
\midrule
MiniMax M2.5 & Proposed step at risk of proceeding with incomplete data & The selected state-conditioned intervention passed its recorded repeated-baseline promotion rule; generic same-boundary and suppression alternatives did not. \\
Granite 4.1-30B & Proposed call to an unknown API path & Several response variants were screened at the same boundary and condition; the selected variant and a bare-suppression alternative both changed task outcomes. \\
\bottomrule
\end{tabular}
\caption{AppWorld pre-execution interventions. These are mechanistic
screening contrasts, not additional frozen test portfolio estimates.}
\label{tab:appworld_interventions}
\end{table}

The selected Granite response variant happened to contain language about
pagination, although its condition identified an unknown API path. Its
outcome therefore does not establish that pagination instructions repair
unknown APIs: the measured treatment is the \emph{complete}
condition--boundary--intervention combination. In the held-in
candidate screen, the selected Granite variant fired on 37 episodes
and showed a $+6$ firing-attributed net but a $+3$ whole-corpus net;
a no-text suppression alternative showed a $+5$ firing-attributed
net. These are \emph{screening diagnostics}, not additive effects or
frozen test gains, and they do not isolate the effect of the
pagination wording. Earlier post-execution retry variants did not
survive the same campaign's screening.

The main AppWorld table reports the test MiniMax TGC change from its
$55.2\%$ native reference to $60.6\%$, and Granite from $26.7\%$ to
$30.0\%$. MiniMax and Granite have relatively few treatment and native
repeats: nominally identical configurations can differ by roughly
$2$--$5$ successful tasks per $90$-task pass. Consequently, small
point-estimate margins---particularly Granite's $+3.3$ percentage
points---remain sensitive to repeat sampling. The paper therefore makes
a task-level TGC claim, not a claim of improved scenario-level completion or a uniformly successful
intervention across all hosts. Qwen's \anchoropt test result remains
unmeasured under a comparable completion-cap protocol, as stated in
Appendix~\ref{app:experimental_setup}.

\subsection{Repeated-Execution Reliability on \texorpdfstring{$\tau$}{tau}-bench}
\label{app:tau2_frameworks}

For a task with $c$ successes in $n$ executions, $\mathrm{pass}^k$ is the
fraction of $k$-trial subsets in which the task succeeds every time,
$\binom{c}{k}/\binom{n}{k}$, averaged across tasks. The study covers nine
host--domain cells and uses four trials per side for the reported
\anchoropt evaluations. Table~\ref{tab:tau2_primary} gives the
corresponding single-run results. Each baseline framework is compared
with its own native measurement; these separately sampled references
should not be read as one shared paired control.

\begin{table}[t]
\centering
\small
\setlength{\tabcolsep}{3pt}
\renewcommand{\arraystretch}{1.15}
\begin{adjustbox}{max width=\linewidth}
\begin{tabular}{@{}llrrrr@{}}
\toprule
\textbf{Host} & \textbf{Domain} & $H_0$ (\anchoropt arm) & \textbf{\anchoropt} & \textbf{GEPA} $\Delta$ & \textbf{Self-Harness} $\Delta$ \\
\midrule
MiniMax M2.5 & airline & 68.8 & 77.5 & +3.8 & +2.5 \\
 & retail & 81.9 & 81.9 & +1.2 & $-2.5$ \\
 & telecom & 98.1 & 98.1 & 0.0 & +1.2 \\
\addlinespace[2pt]
Qwen3.6-35B & airline & 80.0 & 83.8 & $-5.0$ & $-15.0$ \\
 & retail & 81.2 & 77.5 & $-8.8$ & $-2.5$ \\
 & telecom & 99.4 & 100.0 & 0.0 & 0.0 \\
\addlinespace[2pt]
Granite 4.1-30B & airline & 18.8 & 35.0 & +8.8 & $-2.5$ \\
 & retail & 69.4 & 73.1 & $-0.6$ & +4.4 \\
 & telecom & 51.2 & 54.4 & 0.0 & $-2.5$ \\
\bottomrule
\end{tabular}
\end{adjustbox}
\caption{$\tau$-bench test $\mathrm{pass}^1$ (\%). GEPA and
Self-Harness columns show percentage-point changes relative to
\emph{their respective} native measurements, not the displayed \anchoropt
native column. The frameworks used different search depths and
numbers of baseline repetitions; these cross-method deltas are
contextual rather than a matched-budget comparison.}
\label{tab:tau2_primary}
\end{table}

The Granite airline cell supports the focused reliability conclusion
in Section~\ref{sec:reliability}: $\mathrm{pass}^1$ increases from
$0.188$ to $0.350$, while $\mathrm{pass}^4$ increases from $0$ to
$0.350$ (seven of twenty tasks succeed in all four runs). On the
separate airline training split, the learned controller succeeds on
$16/30$ tasks; five native-harness runs each succeed on $10$--$12/30$.
This replication supports the Granite-airline result but does not
establish comparable reliability gains in other cells. Reliability
is not uniformly improved: on MiniMax airline, $\mathrm{pass}^1$
increases from $0.688$ to $0.775$ while $\mathrm{pass}^4$ decreases
from $0.600$ to $0.450$. Thus, improvements in average task success
do not by themselves establish repeated-execution reliability.

The nine-cell \anchoropt mean gain in $\mathrm{pass}^1$ is $3.6$
percentage points, but the four-run reliability improvement is
concentrated in the Granite airline setting. Two telecom cells are
at or near ceiling, and some cell-level differences are comparable
to variation across independent native runs. This study installs only
one learned controller per cell, rather than a converged sequential
portfolio; the baselines use their own optimization procedures and
budgets. These features limit broader cross-method or cross-domain
claims from the table.

\section{Constraint-Aware Runtime Control on CCTU}
\label{app:cctu}

\paragraph{Dataset and controller.}
CCTU~\citep{ye2026cctu} tests task completion under constraints on
resource use, tool calls, arguments, and responses. We evaluate one
human-authored, state-conditioned controller, not a complete autonomously
learned constraint portfolio. On Qwen3.6-35B, the controller examines a
drafted response at the post-generation/pre-execution boundary and
checks whether it exceeds the task's response-length limit. If the
agent has not yet called a tool, it asks the model to perform the
necessary retrieval; after tool use, it instead emphasizes completing
the task within the remaining interaction budget. The two branches
are mutually exclusive and each fires at most once per episode in
the deployed configuration.

\paragraph{Violation reduction and task outcomes.}
We use $140$ training and $60$ test tasks, with two evaluations per
task. Table~\ref{tab:cctu_results} separates violations from completion
metrics. Total violations decrease on both splits, but solve rate and
perfect solve rate are unchanged; training accuracy decreases slightly.
The experiment therefore demonstrates selective mitigation of a local
constraint failure, not comprehensive constraint enforcement or an
increase in task completion.

\begin{table}[t]
\centering
\small
\setlength{\tabcolsep}{7pt}
\begin{tabular}{lcc}
\toprule
Measure & Training & Test \\
\midrule
Total violations & $3726\to3294$ ($-11.6\%$) & $1866\to1702$ ($-8.8\%$) \\
Length violations & $786\to598$ & $538\to488$ \\
Accuracy (\%) & $23.57\to22.86$ & $20.00\to20.00$ \\
Solve rate (\%) & $9.29\to9.29$ & $3.33\to3.33$ \\
Perfect solve rate (\%) & $6.43\to6.43$ & $3.33\to3.33$ \\
\bottomrule
\end{tabular}
\caption{CCTU: native harness $\to$ one state-conditioned controller.
Violation counts aggregate two evaluations per task.}
\label{tab:cctu_results}
\end{table}

\paragraph{Intervention-frequency ablation.}
On training episodes, the one-shot policy removes $188$ length
violations while introducing $23$ redundant identical tool calls.
Firing on every eligible turn removes $326$ length violations but
introduces $409$ redundant calls. The additional violation reduction
therefore incurs considerably more execution waste. This is a
focused illustration of the need to evaluate downstream task value
and intervention cost jointly, rather than optimizing the number
of local violations prevented.

The controller targets one observable condition and leaves other
constraint classes unresolved. Its two evaluations per task use a
deterministic single-worker setup; these repeated records should not
be mistaken for a resampling-based estimate of generalization.

\section{Autonomous and Human-Guided Controller Discovery}
\label{app:autonomy}

\subsection{Protocol and Distinct Roles}
\label{app:rediscovery}

The human-guided BFCL progression uses author input to identify
conditions and draft interventions from residual trajectories;
the runtime still evaluates executable activation and promotes
controllers against the current incumbent. The blind autonomous
progression withholds earlier controller identities, conditions,
policies, and measured gains from the learner. It may reuse matching
frozen native trajectories, but must propose and evaluate new
controllers through the live adapter. These are different learning
conditions: the earlier human-guided progression is not folded into
the blind autonomous portfolio, and its development results are not
an independent test comparison with the autonomous arm.

An acceptance audit distinguishes a proposed controller, one that
is feasible and installed, one that executes a non-\noop action,
and one that satisfies downstream acceptance criteria. Missing
observations or actions at an adapter boundary can prevent a
valid diagnosis from becoming an executable controller. Such cases
are implementation or expressiveness limitations, not negative
measurements of the intended intervention.

\subsection{Human-Guided Progression}

Table~\ref{tab:curated_progression} retains the chronological
\emph{accepted-portfolio} record because it illustrates the sequential
optimization and explicit signal-expansion step in Algorithm~\ref{alg:anchoropt}.
Each row reports the resulting incumbent, not a gain measured for the
named controller in isolation. T4 expands the available signal
representation without changing the installed portfolio.

\begin{table}[t]
\centering
\small
\setlength{\tabcolsep}{4pt}
\begin{tabular}{llrr}
\toprule
Round & Change & Training (\%) & Dev. (\%) \\
\midrule
T0 & Native harness & 30.03 & 16.67 \\
T1 & Capacity recovery & 33.66 & 19.05 \\
T2 & Missing-identifier recovery & 34.65 & 19.05 \\
T3 & Duplicate-identifier suppression & 38.61 & 22.62 \\
T4 & Expand signals; portfolio unchanged & 38.61 & 22.62 \\
T5 & No-tool-call recovery & 42.24 & 26.19 \\
T6 & No-remaining-slots recovery & 43.56 & 34.52 \\
T7 & Blob-overflow handling & 45.87 & 40.48 \\
T8 & Destructive-clear suppression & 47.52 & 40.48 \\
T9 & Weak-retrieval response & 52.48 & 48.81 \\
\bottomrule
\end{tabular}
\caption{Human-guided BFCL progression on its development surfaces.
These figures are not the blind autonomous portfolio's test results.}
\label{tab:curated_progression}
\end{table}

\subsection{Blind Discovery Outcomes and Limits}

The autonomous Opus $\to$ Granite result in the main BFCL table is a
five-controller portfolio: optimization-set success increases from $30.0\%$
to $37.6\%$, and test success from $16.7\%$ to $21.4\%$.
MiniMax's accepted two-controller portfolio increases test
success from $42.7\%$ to $46.7\%$; the Qwen workstream retains
$H_0$. The human-guided progression yields the larger reported
training gain, but its search conditions and evaluation surfaces
are distinct, so this difference is not an estimate of the value
of human guidance under a matched optimization budget.

The blind learner independently identifies a thin-content condition:
a vector retrieval returns successfully but provides insufficient
usable evidence, motivating a selective cross-container merge before
the final response. It also rediscovers an archived no-tool-call
controller without being given its earlier condition or policy. The
thin-content condition is related to the human-guided weak-retrieval
signal, rather than a wholly unrelated failure category. These
examples establish useful autonomous controller discovery while
also showing why observed search failures must be separated from
unavailable adapter signals, incompatible actions, and insufficient
execution evidence. The optimization model is used for attribution
and proposal offline; the resulting portfolio runs around the
fixed host without requiring that model on every task.

\end{document}